\documentclass[10pt,twocolumn,letterpaper]{article}

\usepackage[pagenumbers]{cvpr} 

\usepackage{multirow}

\newcommand{\up}{\textcolor{green!60!black}{$\uparrow$}}

\usepackage{listings}
\lstdefinestyle{prompt}{
  basicstyle=\ttfamily\scriptsize,
  breaklines=true,
  breakatwhitespace=true,
  columns=fullflexible,
  keepspaces=true,
  frame=single,
  framesep=4pt,
  rulecolor=\color{black!30},
  backgroundcolor=\color{black!3},
  xleftmargin=4pt, xrightmargin=4pt,
  showstringspaces=false,
  literate={–}{{--}}1 {—}{{---}}1 {’}{{'}}1 {“}{{``}}1 {”}{{''}}1
}

\definecolor{cvprblue}{rgb}{0.21,0.49,0.74}
\usepackage[pagebackref,breaklinks,colorlinks,allcolors=cvprblue]{hyperref}

\def\confName{CVPR}
\def\confYear{2027}

\title{Knowledge-Guided Geometric Adaptation of Vision–Language Models}

\author{Akash Rao, Sathyanarayanan N. Aakur\\
CSSE Department\\
Auburn University, Auburn, AL, 36849\\
{\tt\small \{azr0187,san0028\}@auburn.edu}
}

\begin{document}
\maketitle
\begin{abstract}
Vision–language models (VLMs) encode rich visual–semantic knowledge, yet their transfer to new tasks and specialized domains is limited by similarity relationships learned during pretraining. We hypothesize that relevant information may already exist within these representations but remain insufficiently emphasized by their native geometry. We introduce KGAlign, a training-free framework that uses structured domain knowledge to identify a shared visual–semantic subspace aligned with downstream requirements. By translating relational knowledge into a target geometry, KGAlign adapts frozen representations without labeled target images or encoder updates. We evaluate two complementary forms of transfer. For functional affordance grounding, which requires action–object reasoning beyond conventional visual recognition, KGAlign improves accuracy by 11.68 percentage points over native CLIP under matched inference. For specialized-domain recognition, KGAlign improves performance across seven biological benchmarks and two remote-sensing datasets, demonstrating its effectiveness across both general-purpose and domain-specialized VLMs.  
Ablations against conventional projections and randomized knowledge further demonstrate the importance of meaningful relational structure. 
\end{abstract}    
\section{Introduction}
\label{sec:intro}
\begin{figure*}
    \centering
    \includegraphics[width=0.9\linewidth]{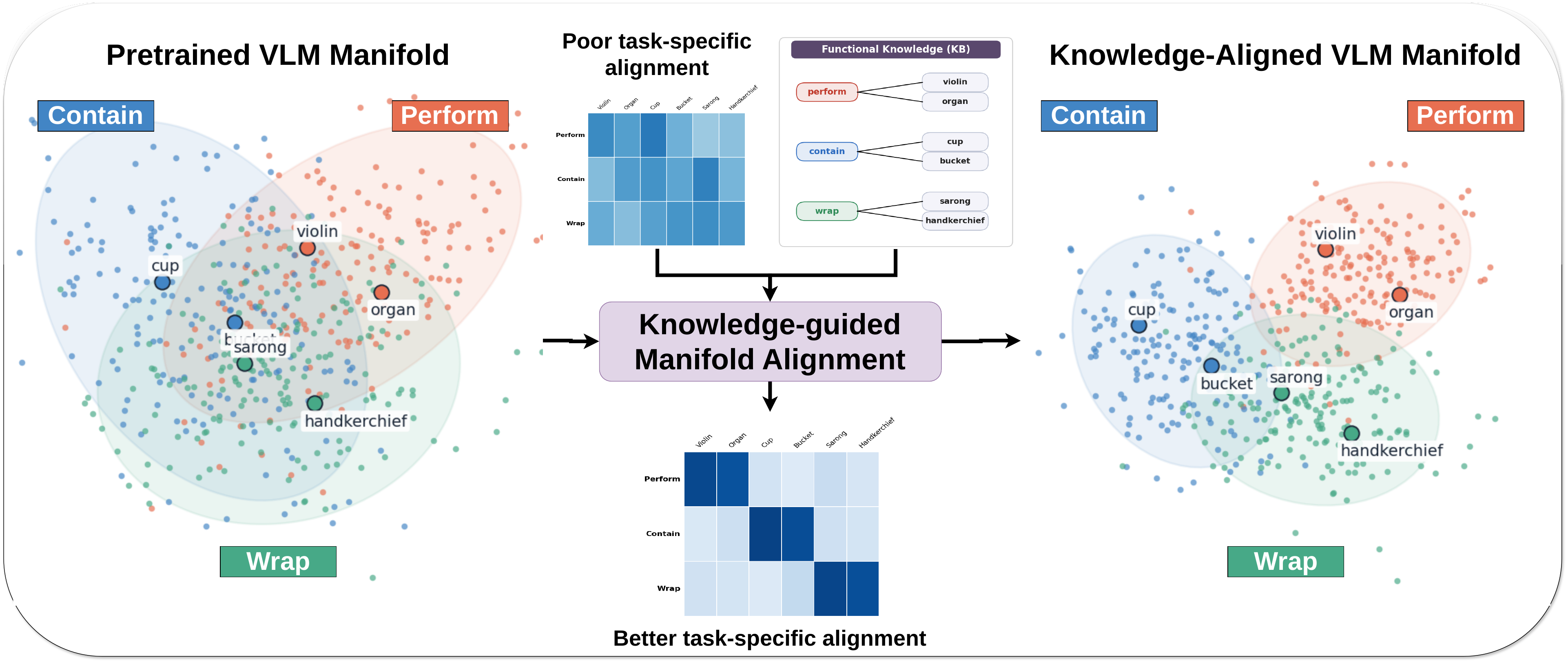}
    \caption{\textbf{Overview.} Pretrained vision-language models (VLMs) encode rich semantic representations, but their embedding geometry may not reflect the relational structure required for downstream tasks. Given structured knowledge, KGAlign reshapes the frozen representation space through training-free geometric alignment, bringing task-relevant concepts into appropriate semantic neighborhoods. Illustrated through functional affordance grounding, this knowledge-aligned geometry enables more effective downstream recognition.
    }
    \label{fig:arch}
\end{figure*}

Vision–language models (VLMs) provide a foundation for visual recognition, achieving strong performance in zero-shot classification~\cite{radford2021clip,jia2021align}, image retrieval~\cite{jia2021align,li2022blip}, and visual grounding~\cite{li2022glip,liu2024groundingdino}. Trained on large-scale image–text pairs~\cite{radford2021clip,schuhmann2022laion}, these models learn shared representations that generalize to unseen categories through natural-language queries. Domain-specialized models such as BioCLIP~\cite{stevens2024bioclip,gu2025bioclip2} further demonstrate the benefits of tailoring these representations to specific domains. However, the similarity relationships learned during pretraining may not adequately reflect the distinctions or associations required by downstream tasks and domains. 
We hypothesize that this limitation stems partly from a mismatch between pretrained similarity relationships and downstream task requirements. Contrastive pretraining~\cite{radford2021clip,jia2021align} emphasizes broad visual--semantic associations that may not capture the relational knowledge needed for specialized tasks. For example, functional affordance grounding~\cite{luo2022agd20k,li2023locate} requires understanding how object properties support particular actions rather than merely recognizing object identities. Existing approaches address such mismatches through domain-specific pretraining, fine-tuning, or learned prompts and adapters~\cite{stevens2024bioclip,wortsman2022wiseft,zhou2022coop,gao2024clipadapter,zhang2022tipadapter,rao2026class}, often requiring additional visual supervision or optimization. Yet, pretrained representations may already encode task-relevant information that their native similarity geometry fails to emphasize.

We introduce KGAlign, a knowledge-guided manifold shaping framework that uses structured domain knowledge to identify a subspace emphasizing these relationships without updating the pretrained encoders. As illustrated in Figure~\ref{fig:arch}, KGAlign translates relationships among semantic concepts into a target geometry and identifies a corresponding orthonormal subspace of the pretrained representation. Applying this projection jointly to visual and textual embeddings enables knowledge-conditioned similarity comparisons without labeled data. By separating knowledge construction from geometric adaptation, KGAlign accommodates diverse knowledge sources (e.g., functional, hierarchical, and domain-specific semantics) within a common framework. 
We evaluate KGAlign across two complementary transfer challenges: adapting to tasks beyond pretrained recognition objectives and transferring to specialized domains without additional visual training. KGAlign improves functional affordance grounding~\cite{chen2025crafte,nguyen2020robot} from 40.31\% to 51.99\% (+11.68 points) over native CLIP under matched inference, surpassing the specialized CRAFT-E baseline. Across seven biological benchmarks~\cite{gu2025bioclip2}, it consistently improves both general-purpose CLIP~\cite{radford2021clip} (23.62\% to 25.86\%) and domain-specialized BioCLIP2~\cite{gu2025bioclip2} (53.29\% to 55.27\%), demonstrating benefits beyond domain-specific pretraining. For cross-dataset transfer from EuroSAT~\cite{helber2019eurosat} to RESISC45~\cite{cheng2017resisc45}, KGAlign improves fine-grained recognition by up to 4.99 percentage points. 

Our main \textbf{contributions} are three-fold. We (i) introduce KGAlign, a training-free framework for adapting frozen VLM representations using structured relational knowledge; (ii) develop a knowledge-conditioned geometric alignment mechanism that maps heterogeneous knowledge into a shared visual–semantic subspace without target-image supervision; and (iii) demonstrate improvements across tasks and domains through functional grounding, seven biological recognition benchmarks, and cross-dataset remote-sensing classification.
\section{Related Work}
\label{sec:prior_work}

\textbf{Geometry and Alignment of Multimodal Representations.} 
Contrastive pretraining arranges image and text embeddings on a shared hypersphere with a characteristic modality gap~\cite{liang2022mind}, and evidence that independently trained models converge toward similar representations~\cite{huh2024platonic} has motivated work on whether this geometry can be used for alignment. Gupta et al.~\cite{gupta2026canonicalizing} show that independently trained multimodal contrastive models such as CLIP \cite{radford2021clip}, SigLIP\cite{zhai2023siglip}, and FLAVA \cite{singh2022flava} are related by a single orthogonal map, up to a global mean shift, and that this one map aligns both the image and text encoders across models. Schnaus et al.~\cite{schnaus2026rosetta} go further and align unimodal vision and language encoders using no paired data at all. Treating the shared geometry of the two embedding spaces as a ``Rosetta stone,'' they estimate a rotation between the spaces from unpaired embeddings alone, and they find that alignment succeeds mainly when the two spaces are geometrically similar. Dag\`es et al.~\cite{dages2025finsler} extends multi-dimensional scaling to Finsler manifolds, which yields embeddings that preserve asymmetric dissimilarities. These works study geometric correspondences, alignment, or distance-preserving embeddings. KGAlign takes a different approach, rather than aligning two representation spaces, it uses external task knowledge to select a different similarity geometry within a single frozen VLM, without retraining the encoders.

\textbf{Knowledge-Guided Vision--Language Representation Adaptation.}
External knowledge about classes, such as descriptive attributes~\cite{menon2023visual} or semantic hierarchies~\cite{novack2023chils}, has been widely used to improve the visual recognition of VLMs. K-LITE~\cite{shen2022klite} enriches class names with external knowledge from sources such as WordNet and Wiktionary during both pretraining and evaluation, which improves transfer to new concepts. CuPL~\cite{pratt2023cupl} uses a large language model to generate customized descriptive prompts for each class and ensembles them into zero-shot classifiers without any additional training. Kan et al.~\cite{kan2023kapt} propose knowledge-aware prompt tuning, which combines discrete prompts built from external knowledge with learned continuous prompts and adapts the visual features to improve generalization to unseen classes. These methods use knowledge to enrich individual class prompts or to learn task-specific parameters, and each class is still matched to images independently. KGAlign instead uses the relationships among semantic anchors to construct a target geometry, and uses that geometry to guide a shared projection.

\textbf{Training-Free and Parameter-Efficient VLM Adaptation.}
Many methods adapt CLIP to downstream tasks without full retraining, either by learning continuous prompt vectors in place of hand-crafted templates~\cite{zhou2022coop} or by attaching lightweight feature adapters to the frozen encoders~\cite{gao2024clipadapter}. KgCoOp~\cite{yao2023kgcoop} extends prompt tuning with a regularization term that keeps the learned prompt embeddings close to those of hand-crafted prompts, which preserves CLIP's general knowledge and improves generalization to unseen classes. Tip-Adapter~\cite{zhang2022tipadapter} avoids training altogether by building a key-value cache from the features and labels of a few-shot training set, and combines the cache predictions with CLIP's zero-shot predictions at inference time. Its fine-tuned variant further improves accuracy by updating the cache keys. These methods either optimize task-specific parameters or depend on labeled target images as a visual support set. KGAlign requires neither, with its adaptation signal coming from semantic relationships among classes rather than from visual examples.

\section{Preliminaries and Background}

\subsection{Vision-Language Pretraining and Geometry}

Vision–language models (VLMs), such as CLIP \cite{radford2021clip}, learn shared visual–semantic representations through contrastive pretraining. Given image and text encoders $f_v{:}\mathcal X{\rightarrow}\mathbb R^D$ and $f_t{:}\mathcal T{\rightarrow}\mathbb R^D$, let $\mathbf v_i$ and $\mathbf t_i$ denote the $\ell_2$-normalized embeddings of an image–text pair $(x_i,c_i)$. For $N$ pairs, the image-to-text contrastive objective is

\begin{equation}    
-\frac{1}{N}\sum_{i=1}^{N}
\log
\frac{\exp(s_{ii}/\tau)}
{\sum_{j=1}^{N}\exp(s_{ij}/\tau)},
\end{equation}

where $s_{ij}{=}\mathbf v_i^\top\mathbf t_j$ and $\tau$ denotes the temperature. The symmetric objective additionally includes a text-to-image counterpart. By encouraging matched pairs to exhibit higher similarity than mismatched pairs, contrastive pretraining establishes a shared embedding geometry that enables zero-shot recognition through cosine similarity. This geometry reflects both the training objective and the visual–semantic relationships represented in the pretraining distribution. General-purpose models such as CLIP capture broad visual–language associations, while domain-specialized models such as BioCLIP \cite{stevens2024bioclip}  learn representations emphasizing distinctions relevant to biological recognition. Thus, although pretrained alignment supports zero-shot transfer, its underlying similarity structure is shaped by the original training distribution and objectives.

\subsection{Target-Task and Domain Alignment Mismatch}
The alignment learned during pretraining may not fully reflect the compatibility relationships required by a different task or domain. For example, recognizing an object and determining whether it affords a particular action require different semantic relationships, while specialized recognition may require distinctions that are insufficiently emphasized by general-purpose representations. 
Formally, let $\mathcal T$ denote a target task and $s_{\mathcal T}^{*}(x,c)$ its ideal image–concept compatibility function. The pretrained VLM instead induces $s_0(x,c){=}\mathbf v(x)^\top\mathbf t(c)$. An alignment mismatch arises when, for a relevant candidate $c^+$ and an alternative $c^-$,

\begin{equation}
\begin{aligned}
s_{\mathcal T}^{}(x,c^+)
&>s_{\mathcal T}^{}(x,c^-),\\
s_0(x,c^+)
&\leq s_0(x,c^-).
\end{aligned}
\end{equation}

Here, $s_{\mathcal T}^{*}$ is conceptual rather than an observable supervision signal. Such disagreement may reflect task-objective mismatch, where downstream compatibility differs from the relationships emphasized during pretraining, or domain shift, where the pretrained alignment becomes less suitable for the target distribution. 
While domain-specific pretraining and fine-tuning address these limitations by updating model parameters, a mismatch need not imply that all target-relevant information is absent. Some relationships may already be encoded but insufficiently emphasized by the native similarity geometry. This motivates investigating whether pretrained alignment can be adapted by reshaping its representation space without additional visual training.

\subsection{Structured Knowledge as an Alignment Signal}

Structured prior knowledge provides an alternative source of information about target-relevant relationships, including functional associations, biological hierarchies, and domain-specific semantic attributes. Unlike visual supervision, such knowledge specifies relationships among concepts rather than direct image–text correspondences. 
Consider semantic anchors $\mathcal C{=}{c_1,\ldots,c_n}$ with frozen text embeddings $\mathbf T\in\mathbb R^{n\times D}$. These embeddings induce a native relational geometry, while external knowledge $\mathcal K$ provides a potentially different target geometry $\mathbf D_{\mathcal K}$ describing task- or domain-specific dissimilarities among the anchors. The two geometries need not agree: concepts semantically similar under pretraining may differ functionally, while semantically distant concepts may share relevant target properties. 
We hypothesize that, when target-relevant relationships are recoverable from the pretrained representation, structured knowledge can guide the selection of a more task-appropriate geometry without modifying either encoder. This does not guarantee improved visual–semantic alignment, since geometric adaptation depends on both knowledge relevance and the pretrained embedding strength.

\textbf{Knowledge-guided shaping versus variance preservation. }
Dimensionality reduction offers a means of modifying embedding geometry without updating model parameters. Principal Component Analysis (PCA) selects an orthonormal projection $\mathbf W{\in}\mathbb R^{D\times d}$ that maximizes variance:
\begin{equation}
\arg\max_{\mathbf W^\top\mathbf W=\mathbf I_d}
\operatorname{tr}(\mathbf W^\top\boldsymbol\Sigma_T\mathbf W),
\end{equation}
where $\boldsymbol\Sigma_T$ is the covariance of the semantic anchors. However, directions of maximum variance need not encode relationships most relevant to a target task. 
In contrast, knowledge-guided manifold shaping seeks a projection whose induced relational geometry better agrees with the target knowledge:

\begin{equation}
\arg\min_{\mathbf W^\top\mathbf W=\mathbf I_d}
\left|
D(\mathbf T\mathbf W)-\mathbf D_{\mathcal K}
\right|_F^2,
\end{equation}

where $D(\cdot)$ constructs pairwise distances in the projected space. This conceptual objective prioritizes target relational consistency rather than variance preservation. In the following section, we develop a practical two-stage approximation using multidimensional scaling and rectangular orthogonal Procrustes alignment to obtain a knowledge-conditioned projection of frozen VLM representations. 

\section{Knowledge-Guided Manifold Shaping}

\subsection{Structured Knowledge to Target Geometry}

KGAlign begins with the observation that external knowledge can provide relational information about the concepts relevant to a downstream task or domain, independently of visual training data. Such knowledge may be represented through graphs, hierarchies, semantic attributes, or textual descriptions. Although these representations differ in structure, each provides evidence about the relative similarity or dissimilarity of concepts under the target task. 
Let $\mathcal K$ denote the available knowledge and $\mathcal C{=}\{c_1,\ldots,c_n\}$ a set of semantic anchors associated with it. The frozen text encoder provides their normalized embeddings $\mathbf T{=}[\mathbf t(c_1),\ldots,\mathbf t(c_n)]^\top{\in}\mathbb R^{n\times D}$. We define a knowledge-to-dissimilarity operator $\mathcal G_{\mathcal K}$ that maps the available relational information into a target dissimilarity matrix:
$\mathbf D_{\mathcal K}{=}\mathcal G_{\mathcal K}(\mathcal C,\mathcal K)\in\mathbb R^{n\times n}$.
Each entry $D_{\mathcal K}(i,j)$ quantifies the dissimilarity between anchors $c_i$ and $c_j$ under the target knowledge. Depending on the knowledge representation, $\mathcal G_{\mathcal K}$ may derive these relationships from graph connectivity, hierarchical proximity, functional or semantic attributes, and similarities between domain-specific descriptions, potentially incorporating pretrained text-embedding distances. 
We assume nonnegative, symmetric dissimilarities with zero diagonal, but not strictly Euclidean.

The resulting $\mathbf D_{\mathcal K}$ serves as a geometric specification of target-relevant relationships. Rather than prescribing new image--text correspondences, it identifies relational structure that a knowledge-aligned representation should approximate. This separates knowledge construction from the mechanism used to reshape the pretrained embedding space, allowing the same geometric adaptation procedure to operate on different forms of knowledge. In Section~\ref{sec:MDS_OPA}, we construct a Euclidean approximation of this target geometry and identify a corresponding projection of the frozen VLM representations. The specific realizations of $\mathcal G_{\mathcal K}$ are detailed alongside the experiments on functional grounding, biological recognition, and remote-sensing scene classification.

\subsection{Knowledge-Conditioned Geometric Projection}
\label{sec:MDS_OPA}

Given the knowledge-derived dissimilarity matrix $\mathbf D_{\mathcal K}$ and pretrained semantic anchors $\mathbf T$, our objective is to identify a transformation that makes the geometry of the frozen representation more consistent with target-relevant relationships. We realize this through two steps: constructing a Euclidean configuration that approximates the knowledge geometry, and aligning the pretrained semantic anchors to this configuration through a constrained projection.

\textbf{Knowledge geometry embedding.} Since $\mathbf D_{\mathcal K}$ need not correspond to exact Euclidean distances, we first obtain a $d$-dimensional target configuration $\mathbf Y_{\mathcal K}\in\mathbb R^{n\times d}$ using metric multidimensional scaling (MDS):
\begin{equation}
\mathbf Y_{\mathcal K}\in
\arg\min_{\mathbf Y\in\mathbb R^{n\times d}}
\sum_{i<j}
\left(
\|\mathbf y_i-\mathbf y_j\|_2
-D_{\mathcal K}(i,j)
\right)^2.
\end{equation}
This procedure identifies coordinates whose pairwise distances approximate the relational structure specified by the knowledge. The resulting configuration is determined by the target relationships rather than by the dominant directions of variation in the pretrained embeddings.

\textbf{Knowledge-conditioned alignment.} We next align the pretrained semantic anchors with $\mathbf Y_{\mathcal K}$ using an orthogonality-constrained Procrustes formulation. Let $\mathbf T_c$ and $\mathbf Y_c$ denote the respective centered anchor and target configurations. We seek
\begin{equation}
\mathbf W_{\mathcal K} =
\arg\max_{\mathbf W^\top\mathbf W=\mathbf I_d}
\operatorname{tr}
\left(
\mathbf W^\top\mathbf T_c^\top\mathbf Y_c
\right),
\end{equation}
where $\mathbf W_{\mathcal K}\in\mathbb R^{D\times d}$ and $d<D$. The orthonormality constraint restricts the transformation to a $d$-dimensional subspace, avoiding unconstrained feature scaling. The solution follows from the thin singular value decomposition $\mathbf T_c^\top\mathbf Y_c=\mathbf U\boldsymbol\Sigma\mathbf V^\top$, yielding $\mathbf W_{\mathcal K}=\mathbf U\mathbf V^\top$, where $\mathbf U\in\mathbb R^{D\times d}$ and $\mathbf V\in\mathbb R^{d\times d}$.

\textbf{Geometric interpretation.} Unlike a square orthogonal transformation, which preserves Euclidean distances, the rectangular projection selectively retains directions of the original representation. For two embeddings $\mathbf a,\mathbf b\in\mathbb R^D$, the projected squared distance satisfies
\[
\|\mathbf W_{\mathcal K}^\top(\mathbf a-\mathbf b)\|_2^2
=
(\mathbf a-\mathbf b)^\top
\mathbf P_{\mathcal K}
(\mathbf a-\mathbf b),
\]
where $\mathbf P_{\mathcal K}=\mathbf W_{\mathcal K}\mathbf W_{\mathcal K}^\top$ is a rank-$d$ orthogonal projector. Thus, relative distances can change according to which semantic directions are retained. Whereas PCA selects these directions to preserve variance, KGAlign selects them through correspondence with the knowledge-derived configuration. The resulting projection provides a knowledge-conditioned geometric adaptation of the pretrained space without modifying the underlying encoders.

\begin{table}[t]
\centering
\resizebox{\columnwidth}{!}{%
\begin{tabular}{lccc}
\toprule
\textbf{Approach} &
\textbf{Acc. $\uparrow$} &
\textbf{MRR $\uparrow$} &
\textbf{nDCG@2 $\uparrow$} \\
\midrule
Object-Aware Oracle      & 100.00 & 69.90 & 76.80 \\
ResNet-RNN               & 60.20 & 65.70 & 76.50 \\
\midrule
ALGO                     & 42.52 & 52.38 & 53.33 \\
CRAFT                    & 44.62 & 58.20 & 61.30 \\
CRAFT-E                  & 48.30 & 59.40 & 63.60 \\
\midrule
CLIP + verb prompting & 38.04 & 55.03 & 56.65 \\
KGAlign-CLIP + verb prompting         & 44.62 & 57.47 & 61.41 \\
CLIP + graph mean        & 40.31 & 56.14 & 58.65 \\
\textbf{KGAlign-CLIP + GraphMean}
                         & \textbf{51.99}
                         & \textbf{60.90}
                         & \textbf{68.04} \\
\bottomrule
\end{tabular}%
}
\caption{Functional affordance grounding results. We report top-1 accuracy for single-affordance grounding and MRR and nDCG@2 for multi-affordance grounding.
}
\label{tab:functional_grounding}
\end{table}

\subsection{Training-Free Vision--Language Adaptation}

Once the knowledge-conditioned projection $\mathbf W_{\mathcal K}$ is obtained, it can be applied to both visual and textual embeddings without modifying the pretrained VLM. Given an image $x$ and a candidate text $c$, let $\mathbf v(x),\mathbf t(c)\in\mathbb R^D$ denote their normalized embeddings. Using the semantic-anchor mean $\boldsymbol\mu_T$ computed during alignment, we obtain the adapted representations as
$\tilde{\mathbf v}(x){=}\operatorname{norm}\left(\mathbf W_{\mathcal K}^{\top}(\mathbf v(x)-\boldsymbol\mu_T)\right)$ and 
$\tilde{\mathbf t}(c){=}\operatorname{norm}\left(\mathbf W_{\mathcal K}^{\top} (\mathbf t(c)-\boldsymbol\mu_T) \right)$,
where $\operatorname{norm}(\mathbf z){=}\mathbf z/\|\mathbf z\|_2$ denotes $\ell_2$ normalization. Applying the same transformation to both modalities preserves a common comparison space while modifying their effective similarity geometry. The resulting knowledge-aligned compatibility score is 
$s_{\mathcal K}(x,c) {=} \tilde{\mathbf v}(x)^\top\tilde{\mathbf t}(c)$.
Unlike the native cosine similarity, $s_{\mathcal K}$ evaluates visual--semantic correspondence within a subspace selected to reflect target-relevant relationships. However, restricting comparison to this subspace may also discard discriminative information retained by the pretrained representation. We can therefore optionally combine native and knowledge-aligned scores:
\begin{equation}
\label{eq:kgalign_fusion}
s_{\mathrm{KGAlign}}(x,c)
=
(1-\alpha)s_0(x,c)
+
\alpha s_{\mathcal K}(x,c),
\end{equation}
where $\alpha\in[0,1]$ controls the contribution of knowledge-conditioned similarity. The endpoints recover native VLM scoring ($\alpha=0$) and projected-only scoring ($\alpha=1$), respectively. Intermediate values balance the original visual--semantic alignment with the relational structure emphasized by the knowledge-conditioned projection. Task-specific inference may additionally incorporate query-conditioned aggregation or normalization of the resulting similarities. 
The adaptation requires neither labeled target images nor gradient-based updates to the visual or textual encoders. The projection is fitted once using frozen semantic anchors and their knowledge-derived relationships, after which it can be reused for unseen images and candidate concepts. For downstream tasks involving additional queries, the native and knowledge-aligned compatibility scores are incorporated into the corresponding inference procedure.

\textbf{Implementation Details.} 
We implement KGAlign using frozen CLIP~\cite{radford2021clip} and BioCLIP2~\cite{gu2025bioclip2}, with $\ell_2$-normalized image and text embeddings. Knowledge-derived dissimilarities are normalized according to their respective representations and embedded using metric MDS (SMACOF~\cite{borg2005modern}). We obtain the knowledge-conditioned projection through centered, SVD-based orthogonal Procrustes alignment and apply it to both modalities, followed by $\ell_2$ normalization and cosine-similarity scoring. Projections are estimated from semantic anchors and their knowledge-derived relationships, without target-image supervision or finetuning.

\begin{table}[t]
\centering
\resizebox{\columnwidth}{!}{%
\begin{tabular}{llccc}
\toprule
\textbf{Inference} &
\textbf{Representation} &
\textbf{Acc.} &
\textbf{MRR} &
\textbf{nDCG@2} \\
\midrule
\multirow{2}{*}{Direct verb}
 & CLIP (512D) & 38.04 & 55.03 & 56.65 \\
 & \textbf{KGAlign-CLIP (32D)}
                 & \textbf{44.62}
                 & \textbf{57.47}
                 & \textbf{61.41} \\
\midrule
\multirow{2}{*}{Graph mean}
 & CLIP (512D) & 40.31 & 56.14 & 58.65 \\
 & \textbf{KGAlign-CLIP (64D)}
                 & \textbf{51.99}
                 & \textbf{60.90}
                 & \textbf{68.04} \\
\midrule
\multirow{2}{*}{Graph max}
 & \textbf{CLIP (512D)}
                 & \textbf{49.72}
                 & \textbf{59.91}
                 & \textbf{65.75} \\
 & KGAlign-CLIP (64D)    & 42.04 & 55.98 & 58.57 \\
\bottomrule
\end{tabular}%
}
\caption{Effect of knowledge-guided geometric adaptation
under matched inference mechanisms. 
Results are averaged over 5 runs.}
\label{tab:geometry_matching}
\end{table}

\section{Experimental Evaluation}
\textbf{Tasks and Metrics.} We evaluate KGAlign across three settings that examine different aspects of training-free vision–language adaptation: (i) functional affordance grounding, where pretrained representations must capture action–object compatibility rather than object identity; (ii) fine-grained biological recognition, where domain-specific knowledge provides the semantic structure for distinguishing biological categories; and (iii) remote-sensing scene classification, where knowledge-derived alignment guides the transfer to unseen scene categories. Functional grounding is evaluated on CRAFT-E \cite{chen2025crafte} using Top-1 accuracy, mean reciprocal rank (MRR), and nDCG@2, including single- and multi-object settings. Biological recognition is evaluated across seven benchmarks (NABirds\cite{vanhorn2015nabirds}, Plankton \cite{ullah2022metaalbum}, Insects \cite{ullah2022metaalbum}, Insects2 \cite{ullah2022metaalbum}, PlantNet \cite{ullah2022metaalbum}, Fungi\cite{ullah2022metaalbum}, and PlantVillage \cite{ullah2022metaalbum}) using zero-shot classification accuracy. Remote-sensing evaluation uses EuroSAT \cite{helber2019eurosat} and RESISC45\cite{cheng2017resisc45}, reporting zero-shot accuracy to assess both source-domain adaptation and cross-dataset transfer.

\textbf{Baselines.} We compare KGAlign against the native zero-shot predictions of frozen general-purpose CLIP \cite{radford2021clip}  and domain-specialized BioCLIP2 \cite{gu2025bioclip2} backbones. To isolate the contribution of knowledge-guided geometry from dimensionality reduction, we include PCA projections of the pretrained semantic embeddings under comparable dimensional settings. Where applicable, we additionally evaluate alternative knowledge constructions and randomized or rewired knowledge controls to examine sensitivity to relational structure. For functional grounding, we compare direct verb–object similarity with graph-based aggregation strategies, including mean and maximum aggregation. For biological recognition, we also report established pretrained-model baselines.
All comparisons use frozen pretrained encoders without target-image fine-tuning. 

\begin{table}[t]
\centering
\resizebox{\columnwidth}{!}{%
\begin{tabular}{lcccc}
\toprule
\multirow{2}{*}{\textbf{Projection}} & \multicolumn{2}{c}{\textbf{Direct verb}} &
   \multicolumn{2}{c}{\textbf{Graph mean}} \\
\cmidrule(lr){2-3}
\cmidrule(lr){4-5}
 &
Acc. & nDCG@2 & Acc. & nDCG@2 \\
\midrule
Native CLIP (512D)
  & 38.52 & 56.34 & 40.72 & 58.48 \\
Random orthogonal
  & 25.08 & 45.32 & 35.49 & 54.77 \\
PCA
  & 36.16 & 54.27 & 50.80 & 66.22 \\
SVD
  & 36.04 & 54.23 & 50.32 & 65.56 \\
Random-target alignment
  & 30.79 & 49.76 & 46.13 & 62.53 \\
Rewired functional graph
  & 31.98 & 50.91 & 46.11 & 63.00 \\
\midrule
KGAlign-CLIP (weighted KG)
  & 43.91 & 61.27 & \textbf{52.60}
  & \textbf{67.66} \\
KGAlign-CLIP (binary KG)
  & \textbf{44.04} & \textbf{61.28}
  & \textbf{52.60} & 67.65 \\
\bottomrule
\end{tabular}%
}
\caption{Geometric and knowledge ablations on functional
grounding. 
Results averaged over 3 runs.
}
\label{tab:opa_ablation}
\end{table}

\subsection{Functional Affordance Grounding}

\textbf{Knowledge construction and evaluation.} We evaluate cross-task transfer to functinoal affordance grounding using the ImageNet-based \cite{deng2009imagenet} functional affordance grounding benchmark \cite{chen2025crafte,nguyen2020robot}. For fair comparison, we follow CRAFTE and construct a functional knowledge graph connecting action verbs, object categories, and intermediate functional properties. Each verb and object is represented by a property-association profile derived from the graph, with relational dissimilarities computed from the corresponding profiles to instantiate $\mathcal G_{\mathcal K}$. The resulting geometry guides KGAlign without using labeled grounding examples. At inference, verb prompting directly compares image embeddings with textual action queries. GraphMean represents each action by aggregating the embeddings of its graph-associated objects and scores candidate images against the functional representation. 
Functional grounding results in Table~\ref{tab:functional_grounding} show that knowledge-conditioned alignment consistently improves grounding performance. 
With direct verb prompting, KGAlign increases top-1 accuracy from 38.04\% to 44.62\%, while improving MRR from 55.03\% to 57.47\% and nDCG@2 from 56.65\% to 61.41\%. The improvement is more pronounced with graph-based inference: KGAlign-CLIP + GraphMean achieves 51.99\% accuracy, compared with 40.31\% for native CLIP + GraphMean.
MRR and nDCG@2 similarly improve by 4.76 and 9.39 points, respectively. KGAlign + GraphMean outperforms the specialized CRAFT-E model, although the supervised ResNet-RNN baseline remains stronger.

\begin{table}[t]
  \centering
  \small
  \begin{tabular}{lcc}
    \toprule
    Method & CLIP & BioCLIP2 \\
    \midrule
    Native                & 23.62 & 53.29 \\
    CuPL-style (single description)~\cite{pratt2023does}    & 24.05 & 18.91 \\
    PCA                           & 25.44 & 54.82 \\
    KGAlign (Ours)                & \textbf{25.86} & \textbf{55.27} \\
    \bottomrule
  \end{tabular}
  \caption{Mean zero-shot top-1 accuracy (\%) across the seven biological benchmarks.
  \emph{CuPL-style} classifies images against one LLM-generated description per class.}
  \label{tab:bio_ablation}
\end{table}

\textbf{Effect of geometric adaptation.} To isolate the contribution of knowledge-guided representation shaping from the inference strategy, Table~\ref{tab:geometry_matching} compares native CLIP and KGAlign-CLIP under identical queries and scoring rules. KGAlign improves performance under direct verb prompting (+6.58 accuracy points) and graph-mean aggregation (+11.68 points), with corresponding gains in MRR and nDCG@2. However, graph-max aggregation exhibits the opposite trend, with accuracy decreasing from 49.72\% to 42.04\%. This distinction suggests that geometric adaptation is particularly effective when functional evidence is aggregated across related concepts, whereas selecting the maximum individual similarity may amplify spurious associations in the projected space. We also see that the benefits of knowledge-guided alignment depend on the interaction between representation geometry and inference.

\begin{table*}[t]
\centering
\resizebox{\textwidth}{!}{
\begin{tabular}{lcccccccc}
\toprule
& \multicolumn{4}{c}{\textbf{Animals}}
& \multicolumn{3}{c}{\textbf{Plants \& Fungi}}
& \multirow{2}{*}{\textbf{Mean}} \\
\cmidrule(lr){2-5}
\cmidrule(lr){6-8}
\textbf{Model}
& \textbf{NABirds} & \textbf{Plankton} & \textbf{Insects} & \textbf{Insects 2}
& \textbf{PlantNet} & \textbf{Fungi} & \textbf{PlantVillage} & \\
\midrule
Random Guessing
& 0.2 & 1.2 & 1.0 & 1.0
& 4.0 & 4.0 & 2.6 & 2.0 \\
\midrule
SigLIP
& 61.7 & 2.4 & 27.3 & 20.7
& 81.8 & 36.9 & 28.5 & 36.19 \\

BioTrove-CLIP
& 39.4 & 1.0 & 20.5 & 15.7
& 64.4 & 38.2 & 15.7 & 27.84 \\

BioCLIP
& 58.8 & 6.1 & 34.9 & 20.5
& 88.2 & 40.9 & 19.0 & 38.34 \\

\midrule

CLIP (ViT-L/14)
& 66.50 & 1.05 & 8.99 & 11.76
& 61.40 & 7.50 & 8.16 & 23.62 \\

{KGAlign-CLIP (Ours)}
& \textbf{68.47}\,\up
& \textbf{1.98}\,\up
& \textbf{10.91}\,\up
& \textbf{13.33}\,\up
& \textbf{66.00}\,\up
& \textbf{10.80}\,\up
& \textbf{9.54}\,\up
& \textbf{25.86}\,\up \\

\midrule
BioCLIP2
& 74.82 & 3.95 & 55.31 & 27.65
& 97.10 & 83.90 & 30.33 & 53.29 \\

{KGAlign-BioCLIP2 (Ours)}
& \textbf{77.11}\,\up
& \textbf{5.61}\,\up
& \textbf{58.82}\,\up
& \textbf{29.51}\,\up
& \textbf{97.30}\,\up
& \textbf{85.90}\,\up
& \textbf{32.63}\,\up
& \textbf{55.27}\,\up \\

\bottomrule
\end{tabular}
}
\caption{Zero-shot classification accuracy (\%) across seven
biological recognition benchmarks.
KGAlign performs training-free adaptation of frozen CLIP-like
representations using target-domain knowledge.
Green upward and red downward arrows indicate improvements
and degradations relative to the corresponding native backbone.
Mean accuracy is computed across all seven datasets.}
\label{tab:biology_comparison}
\end{table*}

\textbf{Geometric and knowledge ablations.} Table~\ref{tab:opa_ablation} examines whether the improvements arise from knowledge-guided alignment rather than dimensionality reduction or arbitrary geometric transformations. Random orthogonal projections substantially degrade performance, while PCA and SVD provide competitive graph-mean results (50.80\% and 50.32\% accuracy), suggesting that retaining informative pretrained directions already benefits functional grounding. Nevertheless, KGAlign achieves the highest graph-mean accuracy (52.60\%) and nDCG@2 (67.66\%), outperforming PCA by 1.80 and 1.44 points, respectively. Replacing the target geometry with random configurations or rewiring the functional graph further reduces performance, supporting the contribution of meaningful relational knowledge. Weighted and binary knowledge graphs yield nearly identical results, suggesting that the relational structure is more consequential than precise edge weights in this setting.

\subsection{Adapting to a specialized domain}

\textbf{Knowledge construction and evaluation.} We evaluate KGAlign for fine-grained biological recognition using seven benchmarks spanning birds, plankton, insects, plants, and fungi. Unlike functional grounding, where knowledge is represented through action--property--object relationships, biological knowledge is derived from taxonomic hierarchies and domain-specific textual descriptions. Taxonomic relationships encode hierarchical proximity among biological categories, while semantic descriptions provide complementary information about their distinguishing attributes. These sources are converted into pairwise dissimilarities through the knowledge-to-geometry operator $\mathcal G_{\mathcal K}$, providing the target geometry for aligning frozen CLIP and BioCLIP2 representations. 
Table~\ref{tab:biology_comparison} reports zero-shot classification accuracy across seven biological benchmarks. KGAlign consistently improves both pretrained backbones across all datasets. For general-purpose CLIP, mean accuracy increases from 23.62\% to 25.86\%, with the largest gains on PlantNet (+4.60 points) and Fungi (+3.30 points). Improvements extend to the biology-specialized BioCLIP2, increasing mean accuracy from 53.29\% to 55.27\%, including gains on Insects (+3.51 points), NABirds (+2.29 points), and PlantVillage (+2.30 points). Compared with alternative adaptation strategies, KGAlign also outperforms PCA and CuPL-style description-based classification on both backbones (Table~\ref{tab:bio_ablation}), indicating benefits beyond dimensionality reduction or textual knowledge augmentation. 

\begin{table}[t]
\centering
\setlength{\tabcolsep}{4pt}
\renewcommand{\arraystretch}{1.12}
\begin{tabular}{llcc}
\toprule
\textbf{KG Source} & \textbf{Alignment} &
\textbf{Coarse $\uparrow$} &
\textbf{Fine $\uparrow$} \\
\midrule
\multicolumn{2}{c}{Native CLIP}
    & 70.31 & 67.52 \\
\midrule
\multirow{3}{*}{Gemini 3}
 & PCA             & 71.08 & 68.05 \\
 & Coarse KG       & 72.98 & \textbf{72.21} \\
 & Hierarchical KG & \textbf{74.70} & 71.44 \\
\midrule
\multirow{3}{*}{GPT-6}
 & PCA             & \textbf{71.97} & 66.98 \\
 & Coarse KG       & 70.96 & 72.39 \\
 & Hierarchical KG & 70.72 & \textbf{72.51} \\
\bottomrule
\end{tabular}
\caption{Effect of knowledge granularity on cross-dataset
transfer from EuroSAT to RESISC45. 
}
\label{tab:kg_granularity}
\end{table}

\begin{figure*}
    \centering
    \begin{tabular}{ccc}
\includegraphics[width=0.3\linewidth]{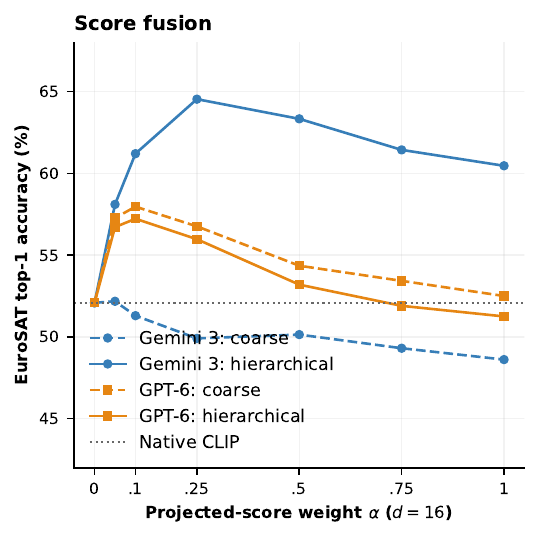} & 
\includegraphics[width=0.3\linewidth]{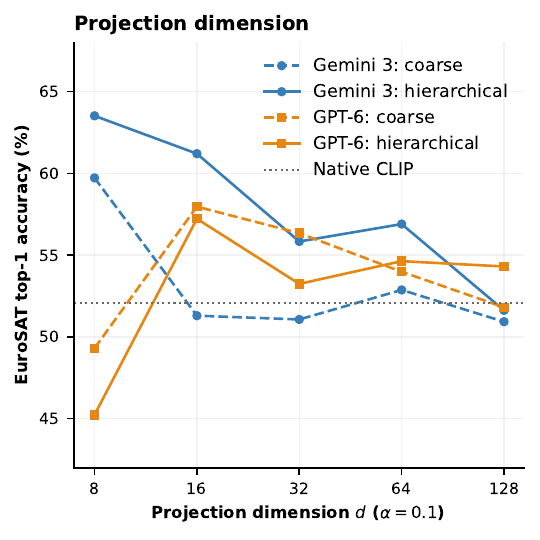} & 
\includegraphics[width=0.3\linewidth]{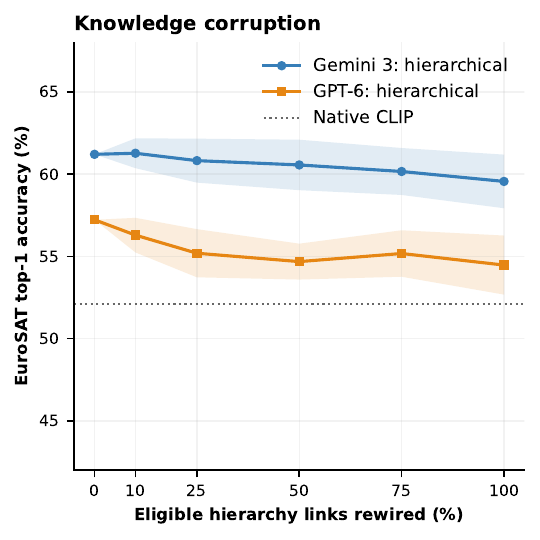} \\
    \end{tabular}
    
    \caption{\textbf{Ablation studies} on EuroSAT. Top-1 accuracy as a function of (a) score fusion weight $\alpha$, (b) projection dimension $d$, and (c) hierarchical knowledge corruption. Shaded regions indicate standard deviation across 20 random rewiring trials.}
    \label{fig:ablation}
\end{figure*}
\subsection{Knowledge Granularity and Dataset Transfer}
We investigate whether the granularity of external knowledge influences how knowledge-conditioned projections generalize across datasets. Using EuroSAT's ten land-cover categories as source knowledge, we construct two independently generated knowledge graphs (Gemini 3 \cite{google2025gemini3} and GPT-6 \cite{openai2026gpt6}), each containing coarse category relationships and finer-grained hierarchical specializations. For each graph, we compare a coarse geometry defined by category-level relationships against a hierarchical geometry incorporating finer semantic distinctions. Both geometries use identical concept anchors, isolating the effect of relational structure. We fit KGAlign using metric MDS and orthogonal Procrustes alignment without target-domain images or annotations, and evaluate transfer on the same 1,684 RESISC45 images under coarse (10-way) and fine (12-way) recognition settings. Native CLIP and PCA serve as baselines ($d{=}16$ and $\alpha{=}0.1$). 
Table~\ref{tab:kg_granularity} shows that knowledge-conditioned alignment improves fine-grained recognition over both native CLIP and PCA for both knowledge sources. For Gemini 3, hierarchical knowledge achieves higher coarse-level accuracy than coarse knowledge (74.70\% versus 72.98\%), whereas coarse knowledge performs better on fine-grained recognition (72.21\% vs. 71.44\%). For GPT-6, hierarchical knowledge slightly improves fine-grained accuracy over coarse knowledge (72.51\% vs. 72.39\%), although neither surpasses PCA on coarse recognition. KGAlign improves fine-grained accuracy over CLIP and its PCA versions. 

\begin{figure}
    \centering
    \begin{tabular}{cc}
    \textbf{(a) CLIP} & \textbf{(b) BioCLIP2}\\
    \includegraphics[width=0.43\linewidth]{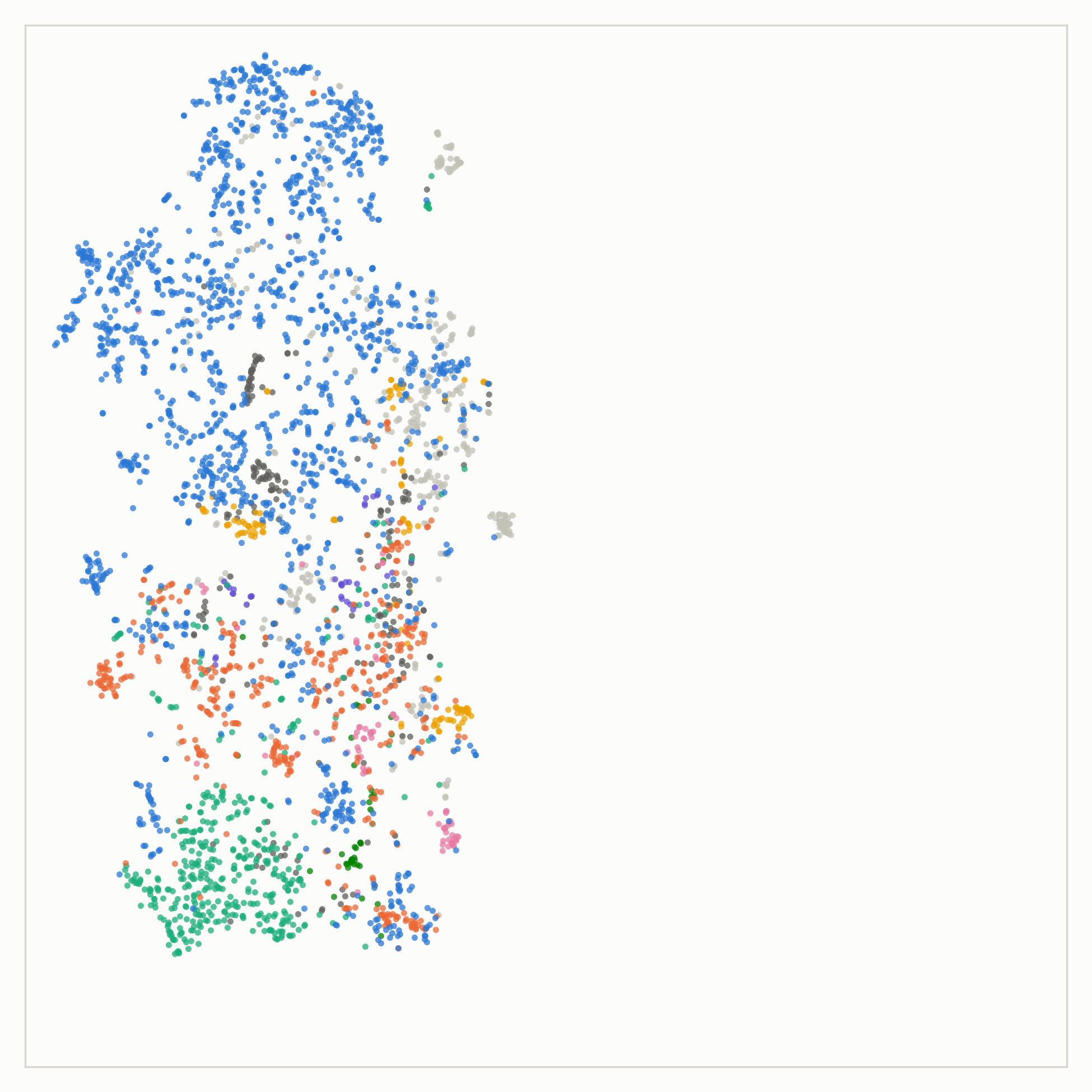}     &  
    \includegraphics[width=0.43\linewidth]{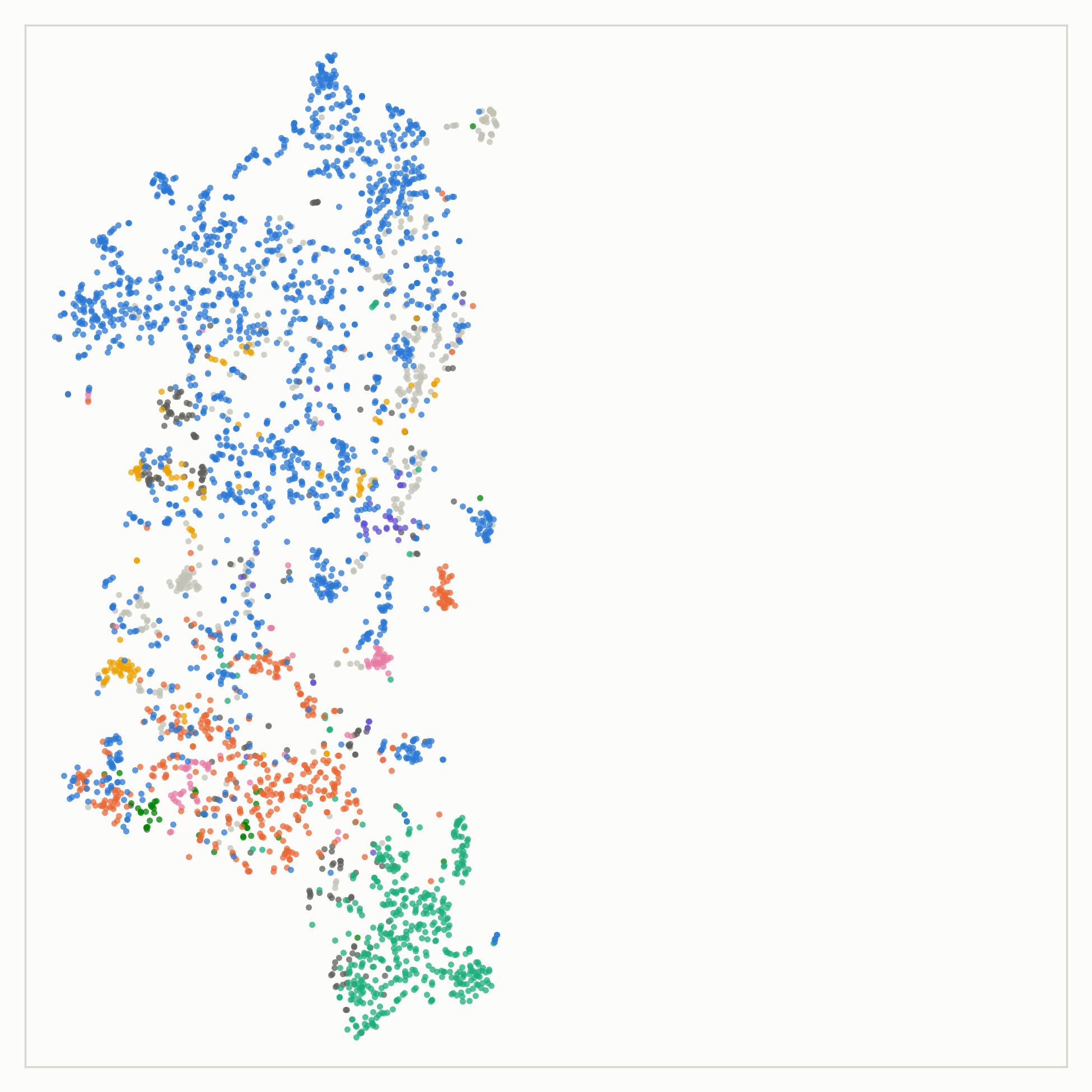}\\
    \textbf{(c) KGAlign-CLIP} & \textbf{(d) KGAlign-BioCLIP2}\\
     \includegraphics[width=0.43\linewidth]{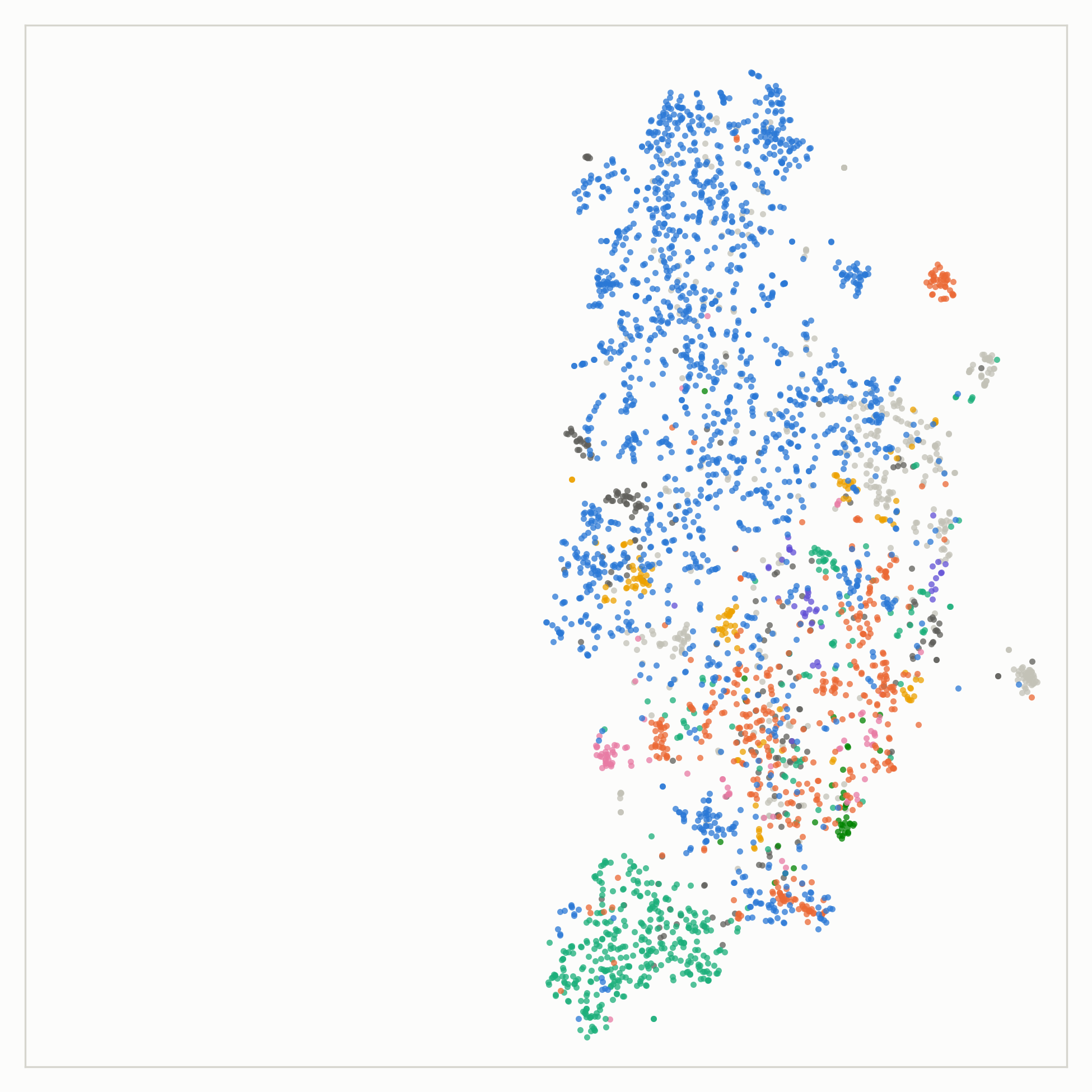}     &  
    \includegraphics[width=0.43\linewidth]{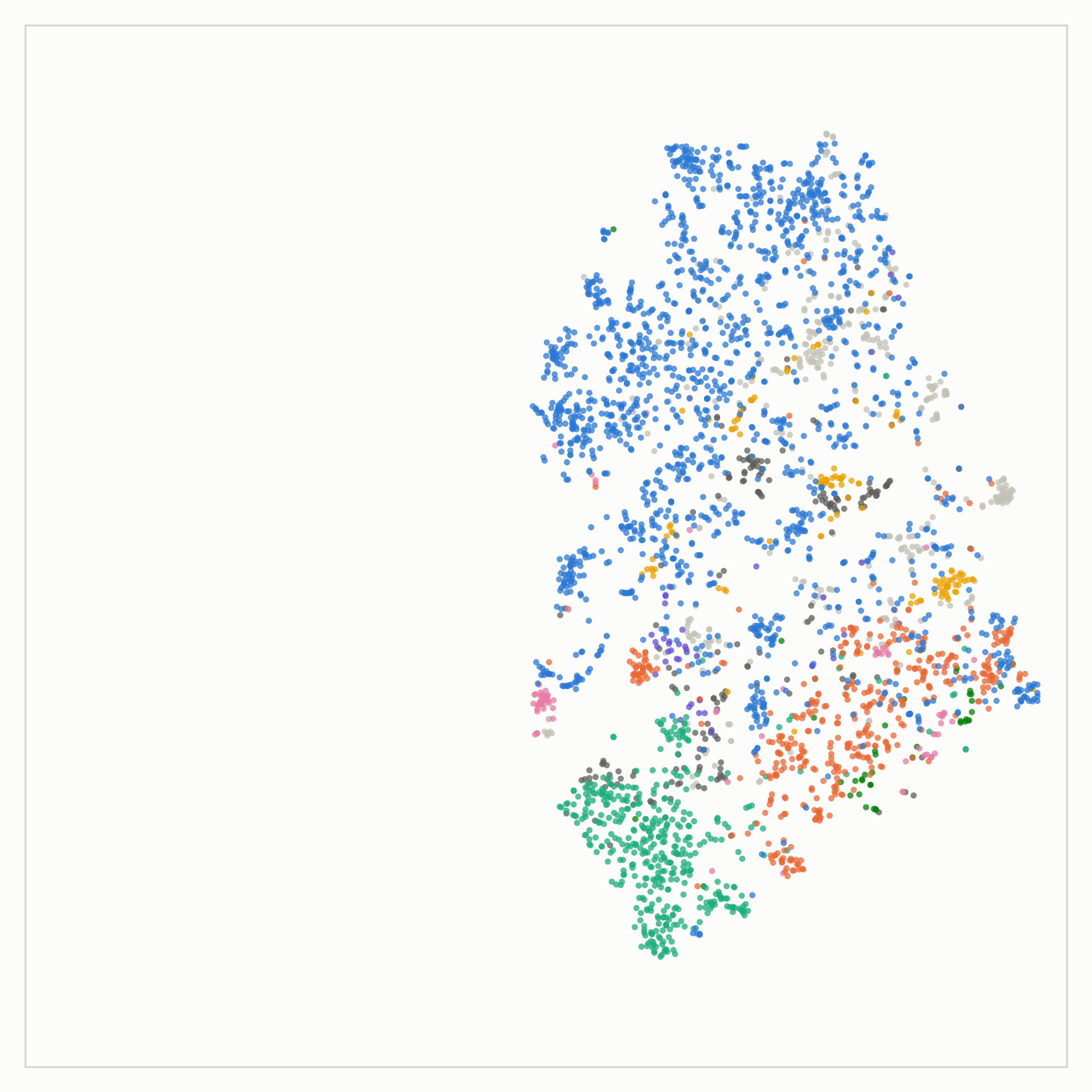}\\
    \multicolumn{2}{c}{\includegraphics[width=0.9\linewidth]{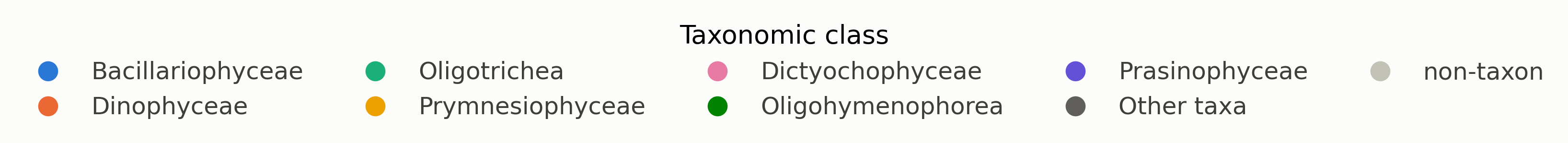}}
    \end{tabular}
    
    \caption{\textbf{Manifold visualization} of native CLIP and BioCLIP2 embeddings (top) and their KGAlign-projected counterparts (bottom) colored by taxonomic class, using t-SNE~\cite{van2008visualizing}. 
    }
    \label{fig:qual}
\end{figure}

\textbf{Ablation Studies.}
We examine KGAlign's sensitivity to score fusion, projection dimensionality, and knowledge-graph corruption and report in Figure~\ref{fig:ablation}. Varying the projected-score weight $\alpha$ reveals that hierarchical knowledge consistently outperforms coarse category relationships, with Gemini 3 achieving its highest accuracy at $\alpha=0.25$ (64.5\%), compared to 52.1\% for native CLIP. Performance declines gradually as $\alpha$ increases further, suggesting that knowledge-aligned representations work best when combined with the original visual-semantic similarities rather than replacing them entirely. Varying the projection dimension $d$ shows that relatively compact projections ($d=8$–$16$) are sufficient for strong performance, particularly with Gemini 3, while increasing dimensionality provides no consistent benefit. Notably, the optimal dimensionality varies across knowledge sources, indicating that projection capacity interacts with the structure of the supplied knowledge. Finally, randomly rewiring hierarchical relationships produces only modest degradation, with Gemini 3 declining from 61.2\% to 59.6\% and GPT-6 from 57.2\% to 54.5\% under complete eligible-edge rewiring.

\textbf{Qualitative Analysis.}
Figure~\ref{fig:qual} illustrates how KGAlign modifies the representation geometry of general-purpose and domain-specialized VLMs. While BioCLIP2 exhibits more pronounced taxonomic organization, knowledge-conditioned projection reorganizes both embedding spaces while broadly preserving their underlying taxonomic structure. Dominant groups such as Bacillariophyceae remain identifiable after projection, despite changes in their spatial distributions, suggesting that KGAlign reshapes existing semantic representations rather than replacing them.

\textbf{Limitations.} KGAlign relies on the relevance and quality of the supplied knowledge, as incomplete or inaccurate relationships may yield less effective geometric adaptations. Moreover, its orthogonal projection operates within the information already encoded by the pretrained representation and cannot introduce visual distinctions absent from that space. Alignment effectiveness can vary with knowledge granularity and projection dimensionality, reflecting the trade-off between emphasizing target-relevant relationships and preserving pretrained discriminative information. 

\section{Conclusion and Future Work}

We presented KGAlign, a training-free framework that uses structured domain knowledge to adapt the embedding geometry of frozen vision–language representations. By identifying knowledge-conditioned subspaces, KGAlign emphasizes task-relevant relationships without labeled target images or fine-tuning. Experiments across functional affordance grounding, seven biological recognition benchmarks, and cross-dataset remote-sensing classification demonstrate consistent improvements across different tasks, domains, and pretrained backbones. Extensive ablations highlight the importance of meaningful relational structure beyond dimensionality reduction. Future work will investigate adaptive knowledge selection, richer geometric transformations, and mechanisms for incorporating evolving knowledge to support more complex open-world recognition and reasoning tasks.

\section{LLM Usage Statement}
\textbf{LLM Usage Statement:} Large language models (LLMs), specifically ChatGPT 6.1 and Claude, were used to verify mathematical calculations, refine writing, debug code, and generate knowledge graphs for experiments. All LLM-generated outputs were carefully reviewed and validated by the authors, who take full responsibility for the accuracy and integrity of the final content.
{
    \small
    \bibliographystyle{ieeenat_fullname}
    \bibliography{main}

@String(IJCV = {Int. J. Comput. Vis.})

@String(CVPR= {IEEE Conf. Comput. Vis. Pattern Recog.})

@String(ICCV= {Int. Conf. Comput. Vis.})

@String(ECCV= {Eur. Conf. Comput. Vis.})

@String(ICLR = {Int. Conf. Learn. Represent.})

@String(IJCV  = {IJCV})

@String(CVPR  = {CVPR})

@String(ICCV  = {ICCV})

@String(ECCV  = {ECCV})

@String(ICLR  = {ICLR})

@inproceedings{liang2022mind,
  title     = {Mind the Gap: Understanding the Modality Gap in Multi-modal Contrastive Representation Learning},
  author    = {Liang, Weixin and Zhang, Yuhui and Kwon, Yongchan and Yeung, Serena and Zou, James},
  booktitle = {Advances in Neural Information Processing Systems (NeurIPS)},
  year      = {2022}
}

@inproceedings{huh2024platonic,
  title     = {The Platonic Representation Hypothesis},
  author    = {Huh, Minyoung and Cheung, Brian and Wang, Tongzhou and Isola, Phillip},
  booktitle = {International Conference on Machine Learning (ICML)},
  year      = {2024}
}

@article{gupta2026canonicalizing,
  title   = {Canonicalizing Multimodal Contrastive Representation Learning},
  author  = {Gupta, Sharut and Kansal, Sanyam and Jegelka, Stefanie and Isola, Phillip and Garg, Vikas},
  journal = {arXiv preprint arXiv:2602.17584},
  year    = {2026}
}

@article{schnaus2026rosetta,
  title   = {Shared Geometry as a Rosetta Stone: Cross-Modal Alignment Without Paired Data},
  author  = {Schnaus, Dominik and Dag{\`e}s, Thomas and Cremers, Daniel and Wang, Xi and Isola, Phillip},
  journal = {arXiv preprint arXiv:2610.09411},
  year    = {2026}
}

@inproceedings{dages2025finsler,
  title     = {Finsler Multi-Dimensional Scaling: Manifold Learning for Asymmetric Dimensionality Reduction and Embedding},
  author    = {Dag{\`e}s, Thomas and Weber, Simon and Lin, Ya-Wei Eileen and Talmon, Ronen and Cremers, Daniel and Lindenbaum, Michael and Bruckstein, Alfred M. and Kimmel, Ron},
  booktitle = {Proceedings of the IEEE/CVF Conference on Computer Vision and Pattern Recognition (CVPR)},
  year      = {2025}
}

@inproceedings{menon2023visual,
  title     = {Visual Classification via Description from Large Language Models},
  author    = {Menon, Sachit and Vondrick, Carl},
  booktitle = {International Conference on Learning Representations (ICLR)},
  year      = {2023}
}

@inproceedings{novack2023chils,
  title     = {{CHiLS}: Zero-Shot Image Classification with Hierarchical Label Sets},
  author    = {Novack, Zachary and McAuley, Julian and Lipton, Zachary C. and Garg, Saurabh},
  booktitle = {International Conference on Machine Learning (ICML)},
  year      = {2023}
}

@inproceedings{shen2022klite,
  title     = {{K-LITE}: Learning Transferable Visual Models with External Knowledge},
  author    = {Shen, Sheng and Li, Chunyuan and Hu, Xiaowei and Xie, Yujia and Yang, Jianwei and Zhang, Pengchuan and Gan, Zhe and Wang, Lijuan and Yuan, Lu and Liu, Ce and Keutzer, Kurt and Darrell, Trevor and Rohrbach, Anna and Gao, Jianfeng},
  booktitle = {Advances in Neural Information Processing Systems (NeurIPS)},
  year      = {2022}
}

@inproceedings{pratt2023cupl,
  title     = {What Does a Platypus Look Like? Generating Customized Prompts for Zero-Shot Image Classification},
  author    = {Pratt, Sarah and Covert, Ian and Liu, Rosanne and Farhadi, Ali},
  booktitle = {Proceedings of the IEEE/CVF International Conference on Computer Vision (ICCV)},
  year      = {2023}
}

@inproceedings{kan2023kapt,
  title     = {Knowledge-Aware Prompt Tuning for Generalizable Vision-Language Models},
  author    = {Kan, Baoshuo and Wang, Teng and Lu, Wenpeng and Zhen, Xiantong and Guan, Weili and Zheng, Feng},
  booktitle = {Proceedings of the IEEE/CVF International Conference on Computer Vision (ICCV)},
  year      = {2023}
}

@article{zhou2022coop,
  title   = {Learning to Prompt for Vision-Language Models},
  author  = {Zhou, Kaiyang and Yang, Jingkang and Loy, Chen Change and Liu, Ziwei},
  journal = {International Journal of Computer Vision (IJCV)},
  year    = {2022}
}

@article{gao2024clipadapter,
  title   = {{CLIP-Adapter}: Better Vision-Language Models with Feature Adapters},
  author  = {Gao, Peng and Geng, Shijie and Zhang, Renrui and Ma, Teli and Fang, Rongyao and Zhang, Yongfeng and Li, Hongsheng and Qiao, Yu},
  journal = {International Journal of Computer Vision (IJCV)},
  year    = {2024}
}

@inproceedings{yao2023kgcoop,
  title     = {Visual-Language Prompt Tuning with Knowledge-Guided Context Optimization},
  author    = {Yao, Hantao and Zhang, Rui and Xu, Changsheng},
  booktitle = {Proceedings of the IEEE/CVF Conference on Computer Vision and Pattern Recognition (CVPR)},
  year      = {2023}
}

@inproceedings{zhang2022tipadapter,
  title     = {{Tip-Adapter}: Training-Free Adaption of {CLIP} for Few-Shot Classification},
  author    = {Zhang, Renrui and Zhang, Wei and Fang, Rongyao and Gao, Peng and Li, Kunchang and Dai, Jifeng and Qiao, Yu and Li, Hongsheng},
  booktitle = {European Conference on Computer Vision (ECCV)},
  year      = {2022}
}

@inproceedings{radford2021clip,
  title     = {Learning Transferable Visual Models From Natural Language Supervision},
  author    = {Radford, Alec and Kim, Jong Wook and Hallacy, Chris and Ramesh, Aditya and Goh, Gabriel and Agarwal, Sandhini and Sastry, Girish and Askell, Amanda and Mishkin, Pamela and Clark, Jack and Krueger, Gretchen and Sutskever, Ilya},
  booktitle = {International Conference on Machine Learning (ICML)},
  year      = {2021}
}

@inproceedings{jia2021align,
  title     = {Scaling Up Visual and Vision-Language Representation Learning With Noisy Text Supervision},
  author    = {Jia, Chao and Yang, Yinfei and Xia, Ye and Chen, Yi-Ting and Parekh, Zarana and Pham, Hieu and Le, Quoc and Sung, Yun-Hsuan and Li, Zhen and Duerig, Tom},
  booktitle = {International Conference on Machine Learning (ICML)},
  year      = {2021}
}

@inproceedings{li2022blip,
  title     = {{BLIP}: Bootstrapping Language-Image Pre-training for Unified Vision-Language Understanding and Generation},
  author    = {Li, Junnan and Li, Dongxu and Xiong, Caiming and Hoi, Steven},
  booktitle = {International Conference on Machine Learning (ICML)},
  year      = {2022}
}

@inproceedings{li2022glip,
  title     = {Grounded Language-Image Pre-training},
  author    = {Li, Liunian Harold and Zhang, Pengchuan and Zhang, Haotian and Yang, Jianwei and Li, Chunyuan and Zhong, Yiwu and Wang, Lijuan and Yuan, Lu and Zhang, Lei and Hwang, Jenq-Neng and Chang, Kai-Wei and Gao, Jianfeng},
  booktitle = {Proceedings of the IEEE/CVF Conference on Computer Vision and Pattern Recognition (CVPR)},
  year      = {2022}
}

@inproceedings{liu2024groundingdino,
  title     = {Grounding {DINO}: Marrying {DINO} with Grounded Pre-Training for Open-Set Object Detection},
  author    = {Liu, Shilong and Zeng, Zhaoyang and Ren, Tianhe and Li, Feng and Zhang, Hao and Yang, Jie and Jiang, Qing and Li, Chunyuan and Yang, Jianwei and Su, Hang and Zhu, Jun and Zhang, Lei},
  booktitle = {European Conference on Computer Vision (ECCV)},
  year      = {2024}
}

@inproceedings{schuhmann2022laion,
  title     = {{LAION-5B}: An Open Large-Scale Dataset for Training Next Generation Image-Text Models},
  author    = {Schuhmann, Christoph and Beaumont, Romain and Vencu, Richard and Gordon, Cade and Wightman, Ross and Cherti, Mehdi and Coombes, Theo and Katta, Aarush and Mullis, Clayton and Wortsman, Mitchell and Schramowski, Patrick and Kundurthy, Srivatsa and Crowson, Katherine and Schmidt, Ludwig and Kaczmarczyk, Robert and Jitsev, Jenia},
  booktitle = {Advances in Neural Information Processing Systems (NeurIPS) Datasets and Benchmarks Track},
  year      = {2022}
}

@inproceedings{stevens2024bioclip,
  title     = {{BioCLIP}: A Vision Foundation Model for the Tree of Life},
  author    = {Stevens, Samuel and Wu, Jiaman and Thompson, Matthew J. and Campolongo, Elizabeth G. and Song, Chan Hee and Carlyn, David Edward and Dong, Li and Dahdul, Wasila M. and Stewart, Charles and Berger-Wolf, Tanya and Chao, Wei-Lun and Su, Yu},
  booktitle = {Proceedings of the IEEE/CVF Conference on Computer Vision and Pattern Recognition (CVPR)},
  year      = {2024}
}

@inproceedings{luo2022agd20k,
  title     = {Learning Affordance Grounding from Exocentric Images},
  author    = {Luo, Hongchen and Zhai, Wei and Zhang, Jing and Cao, Yang and Tao, Dacheng},
  booktitle = {Proceedings of the IEEE/CVF Conference on Computer Vision and Pattern Recognition (CVPR)},
  year      = {2022}
}

@inproceedings{li2023locate,
  title     = {{LOCATE}: Localize and Transfer Object Parts for Weakly Supervised Affordance Grounding},
  author    = {Li, Gen and Jampani, Varun and Sun, Deqing and Sevilla-Lara, Laura},
  booktitle = {Proceedings of the IEEE/CVF Conference on Computer Vision and Pattern Recognition (CVPR)},
  year      = {2023}
}

@inproceedings{wortsman2022wiseft,
  title     = {Robust Fine-Tuning of Zero-Shot Models},
  author    = {Wortsman, Mitchell and Ilharco, Gabriel and Kim, Jong Wook and Li, Mike and Kornblith, Simon and Roelofs, Rebecca and Gontijo Lopes, Raphael and Hajishirzi, Hannaneh and Farhadi, Ali and Namkoong, Hongseok and Schmidt, Ludwig},
  booktitle = {Proceedings of the IEEE/CVF Conference on Computer Vision and Pattern Recognition (CVPR)},
  year      = {2022}
}

@article{chen2025crafte,
  title   = {{CRAFT-E}: A Neuro-Symbolic Framework for Embodied Affordance Grounding},
  author  = {Chen, Zhou and Lin, Joe and Bulgin, Carson and Aakur, Sathyanarayanan N.},
  journal = {arXiv preprint arXiv:2512.04231},
  year    = {2025}
}

@inproceedings{vanhorn2015nabirds,
  title     = {Building a Bird Recognition App and Large Scale Dataset with Citizen Scientists: The Fine Print in Fine-Grained Dataset Collection},
  author    = {Van Horn, Grant and Branson, Steve and Farrell, Ryan and Haber, Scott and Barry, Jessie and Ipeirotis, Panos and Perona, Pietro and Belongie, Serge},
  booktitle = {Proceedings of the IEEE Conference on Computer Vision and Pattern Recognition (CVPR)},
  year      = {2015}
}

@inproceedings{ullah2022metaalbum,
  title     = {Meta-Album: Multi-domain Meta-Dataset for Few-Shot Image Classification},
  author    = {Ullah, Ihsan and Carri{\'o}n-Ojeda, Dustin and Escalera, Sergio and Guyon, Isabelle and Huisman, Mike and Mohr, Felix and van Rijn, Jan N. and Sun, Haozhe and Vanschoren, Joaquin and Vu, Phan Anh},
  booktitle = {Advances in Neural Information Processing Systems (NeurIPS) Datasets and Benchmarks Track},
  year      = {2022}
}

@article{helber2019eurosat,
  title   = {{EuroSAT}: A Novel Dataset and Deep Learning Benchmark for Land Use and Land Cover Classification},
  author  = {Helber, Patrick and Bischke, Benjamin and Dengel, Andreas and Borth, Damian},
  journal = {IEEE Journal of Selected Topics in Applied Earth Observations and Remote Sensing},
  year    = {2019}
}

@article{cheng2017resisc45,
  title   = {Remote Sensing Image Scene Classification: Benchmark and State of the Art},
  author  = {Cheng, Gong and Han, Junwei and Lu, Xiaoqiang},
  journal = {Proceedings of the IEEE},
  year    = {2017}
}

@inproceedings{gu2025bioclip2,
  title     = {{BioCLIP} 2: Emergent Properties from Scaling Hierarchical Contrastive Learning},
  author    = {Gu, Jianyang and Stevens, Samuel and Campolongo, Elizabeth G. and Thompson, Matthew J. and Zhang, Net and Wu, Jiaman and Kopanev, Andrei and Mai, Zheda and White, Alexander E. and Balhoff, James and Dahdul, Wasila and Rubenstein, Daniel and Lapp, Hilmar and Berger-Wolf, Tanya and Chao, Wei-Lun and Su, Yu},
  booktitle = {Advances in Neural Information Processing Systems (NeurIPS)},
  year      = {2025}
}

@inproceedings{deng2009imagenet,
  title     = {{ImageNet}: A Large-Scale Hierarchical Image Database},
  author    = {Deng, Jia and Dong, Wei and Socher, Richard and Li, Li-Jia and Li, Kai and Fei-Fei, Li},
  booktitle = {Proceedings of the IEEE Conference on Computer Vision and Pattern Recognition (CVPR)},
  year      = {2009}
}

@inproceedings{nguyen2020robot,
  title     = {Robot Object Retrieval with Contextual Natural Language Queries},
  author    = {Nguyen, Thao and Gopalan, Nakul and Patel, Roma and Corsaro, Matt and Pavlick, Ellie and Tellex, Stefanie},
  booktitle = {Robotics: Science and Systems (RSS)},
  year      = {2020}
}

@misc{google2025gemini3,
  title        = {Gemini 3 Pro Model Card},
  author       = {{Google DeepMind}},
  year         = {2025},
  month        = nov,
  howpublished = {\url{...}},
  note         = {Accessed: 2026-11-04}
}

@misc{openai2026gpt6,
  title        = {{GPT-6} System Card},
  author       = {{OpenAI}},
  year         = {2026},
  howpublished = {\url{...}},
  note         = {Accessed: 2026-11-04}
}

@book{borg2005modern,
  title={Modern multidimensional scaling: Theory and applications},
  author={Borg, Ingwer and Groenen, Patrick JF},
  year={2005},
  publisher={Springer}
}

@article{van2008visualizing,
  title={Visualizing data using t-SNE.},
  author={Van der Maaten, Laurens and Hinton, Geoffrey},
  journal={Journal of Machine Learning Research},
  volume={9},
  number={11},
  year={2008}
}

@inproceedings{pratt2023does,
  title={What does a platypus look like? generating customized prompts for zero-shot image classification},
  author={Pratt, Sarah and Covert, Ian and Liu, Rosanne and Farhadi, Ali},
  booktitle={2023 IEEE/CVF International Conference on Computer Vision (ICCV)},
  pages={15645--15655},
  year={2023},
  organization={IEEE}
}

@article{rao2026class,
  title={Class Geometry as Supervision for Sample-Efficient Open-World Detection},
  author={Rao, Akash and Chen, Zhou and Palem, Revanth Reddy and Ramachandran, Udhav and Scimeca, Ruth and Aakur, Sathyanarayanan N},
  journal={arXiv preprint arXiv:2608.12698},
  year={2026}
}

@inproceedings{zhai2023siglip,
  title     = {Sigmoid Loss for Language Image Pre-Training},
  author    = {Zhai, Xiaohua and Mustafa, Basil and Kolesnikov, Alexander and Beyer, Lucas},
  booktitle = {Proceedings of the IEEE/CVF International Conference on Computer Vision (ICCV)},
  pages     = {11975--11986},
  year      = {2023}
}

@inproceedings{singh2022flava,
  title     = {{FLAVA}: A Foundational Language and Vision Alignment Model},
  author    = {Singh, Amanpreet and Hu, Ronghang and Goswami, Vedanuj and Couairon, Guillaume and Galuba, Wojciech and Rohrbach, Marcus and Kiela, Douwe},
  booktitle = {Proceedings of the IEEE/CVF Conference on Computer Vision and Pattern Recognition (CVPR)},
  pages     = {15638--15650},
  year      = {2022}
}
}

\clearpage
\setcounter{page}{1}
\maketitlesupplementary

\section{t-SNE of native and KGAlign embeddings on all biology datasets}
\label{sec:supp_tsne}

We extend the t-SNE analysis of the main paper to the remaining biology datasets:
Fungi, PlantNet, PlantVillage, Insects, Insects2 and NABirds.
In each figure, native and KGAlign embeddings of the same backbone share one joint t-SNE,
so (a) can be compared with (c), and (b) with (d).

\begin{figure*}[p]
  \centering
  \begin{minipage}[t]{0.49\textwidth}
    \centering
    \includegraphics[width=\linewidth]{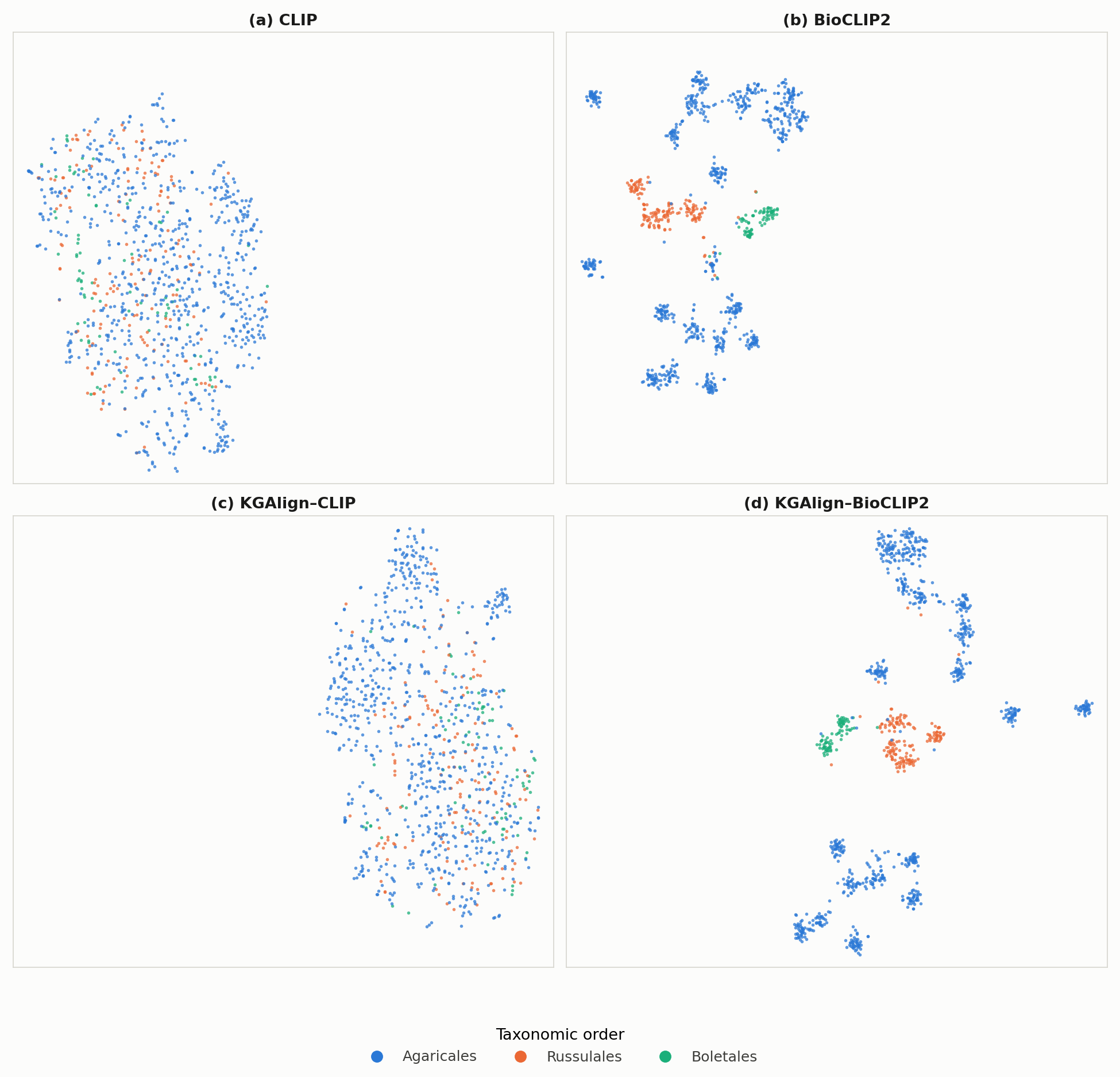}
    \caption{\textbf{Fungi} coloured by taxonomic order.}
    \label{fig:supp_tsne_fungi}
  \end{minipage}\hfill
  \begin{minipage}[t]{0.49\textwidth}
    \centering
    \includegraphics[width=\linewidth]{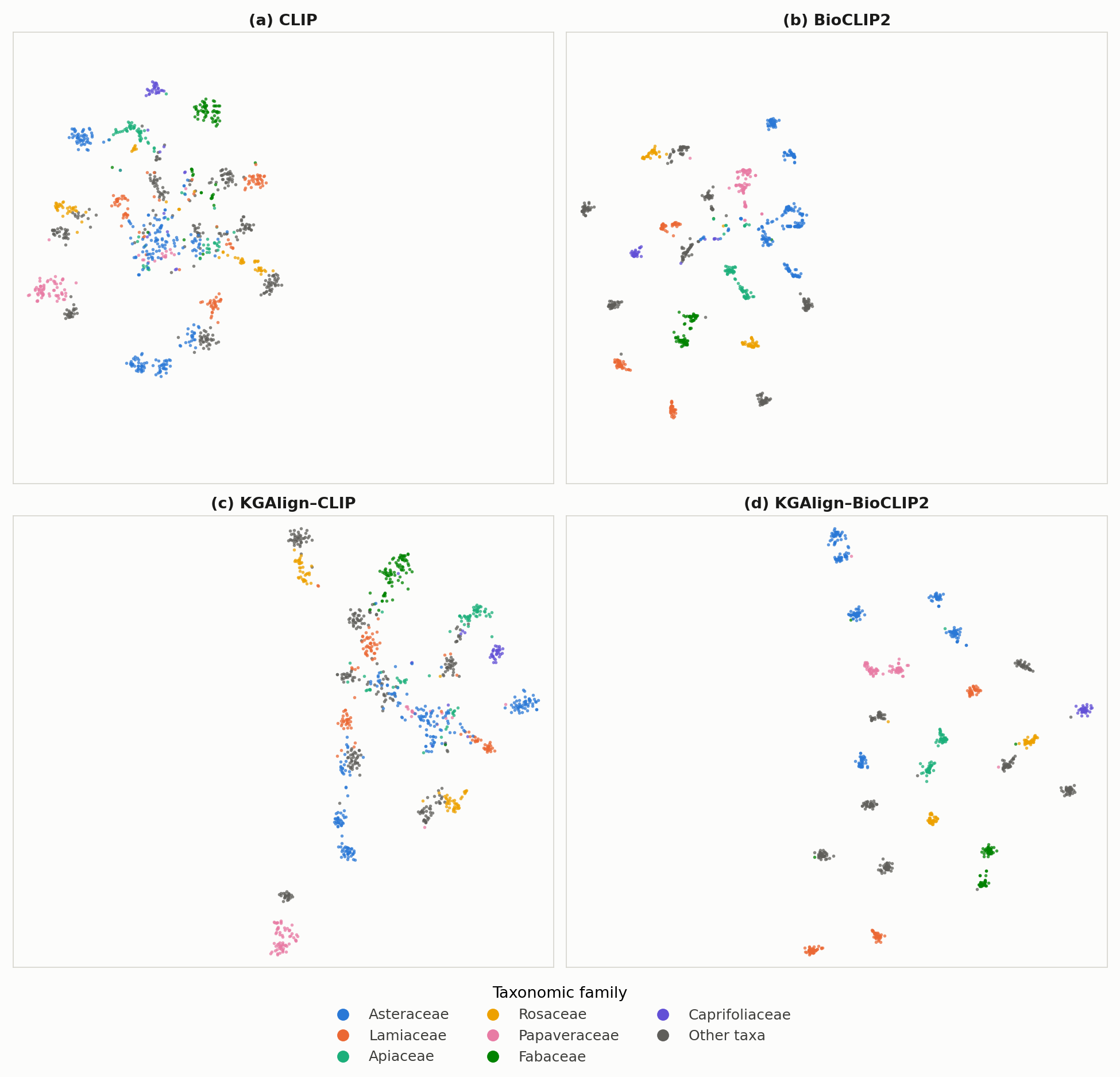}
    \caption{\textbf{PlantNet} coloured by taxonomic family.}
    \label{fig:supp_tsne_plantnet}
  \end{minipage}

  \vspace{8pt}

  \begin{minipage}[t]{0.49\textwidth}
    \centering
    \includegraphics[width=\linewidth]{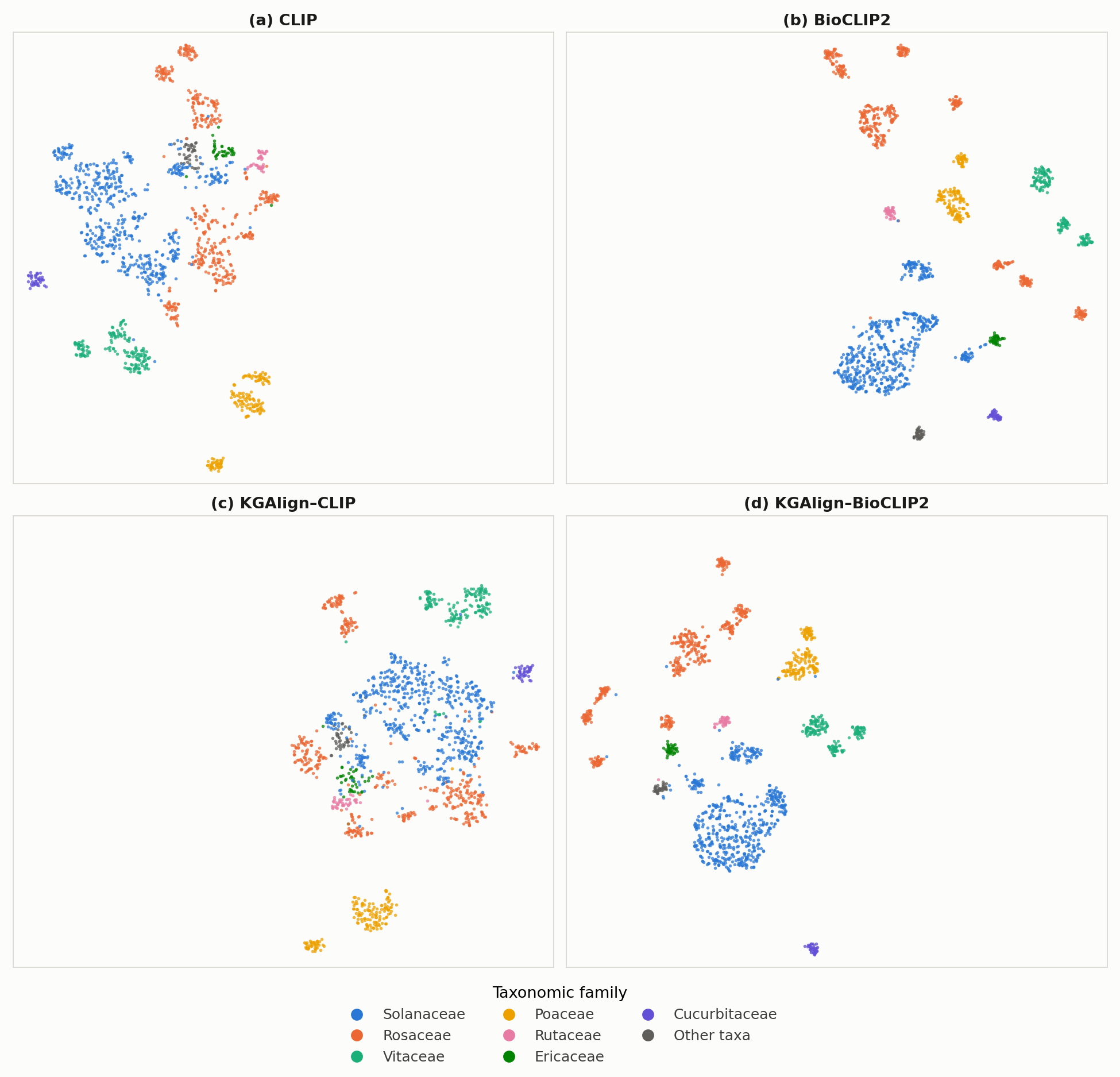}
    \caption{\textbf{PlantVillage} coloured by taxonomic family.}
    \label{fig:supp_tsne_plantvillage}
  \end{minipage}\hfill
  \begin{minipage}[t]{0.49\textwidth}
    \centering
    \includegraphics[width=\linewidth]{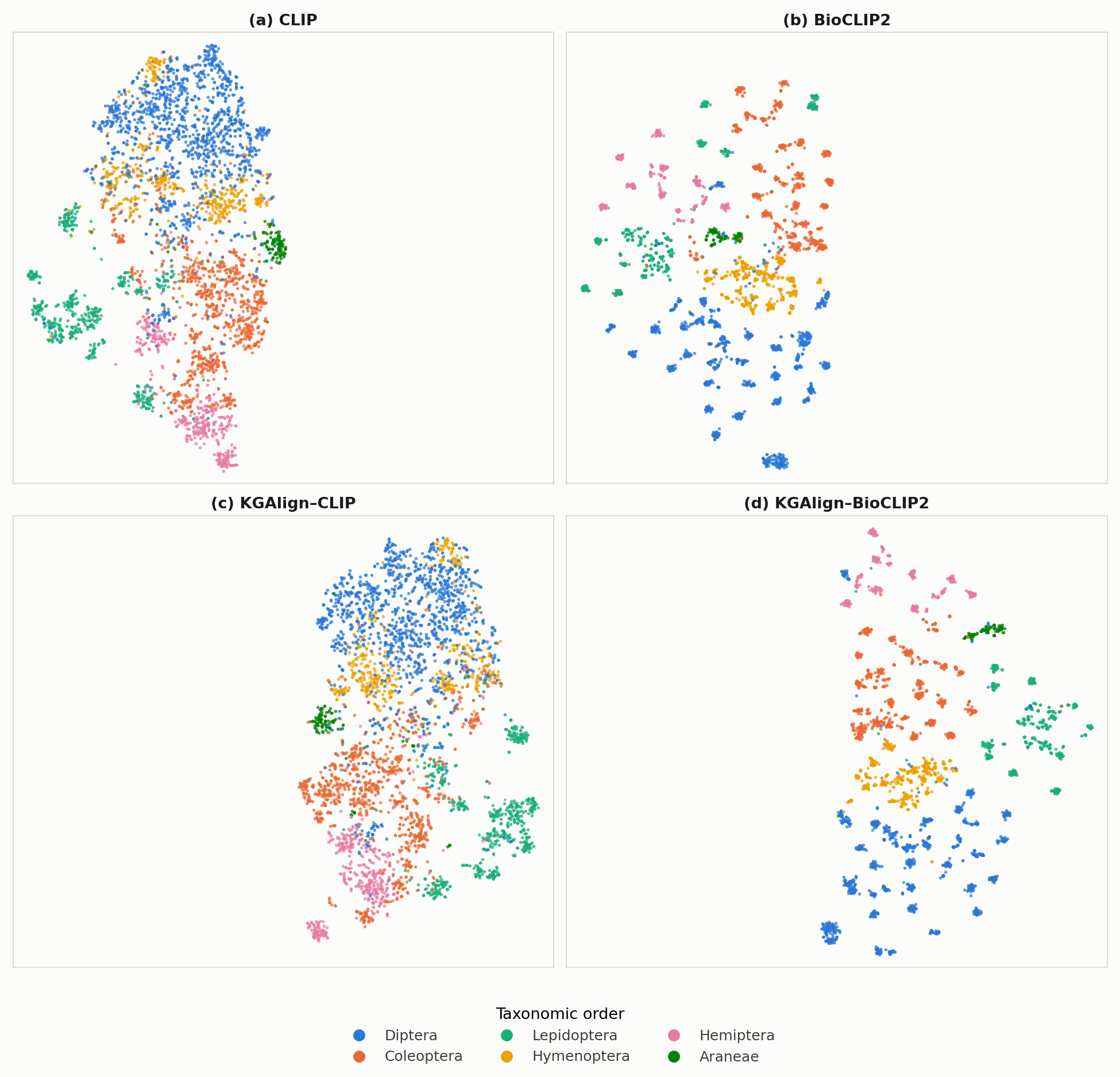}
    \caption{\textbf{Insects} coloured by taxonomic order.}
    \label{fig:supp_tsne_insects}
  \end{minipage}
\end{figure*}

\begin{figure*}[p]
  \centering
  \begin{minipage}[t]{0.49\textwidth}
    \centering
    \includegraphics[width=\linewidth]{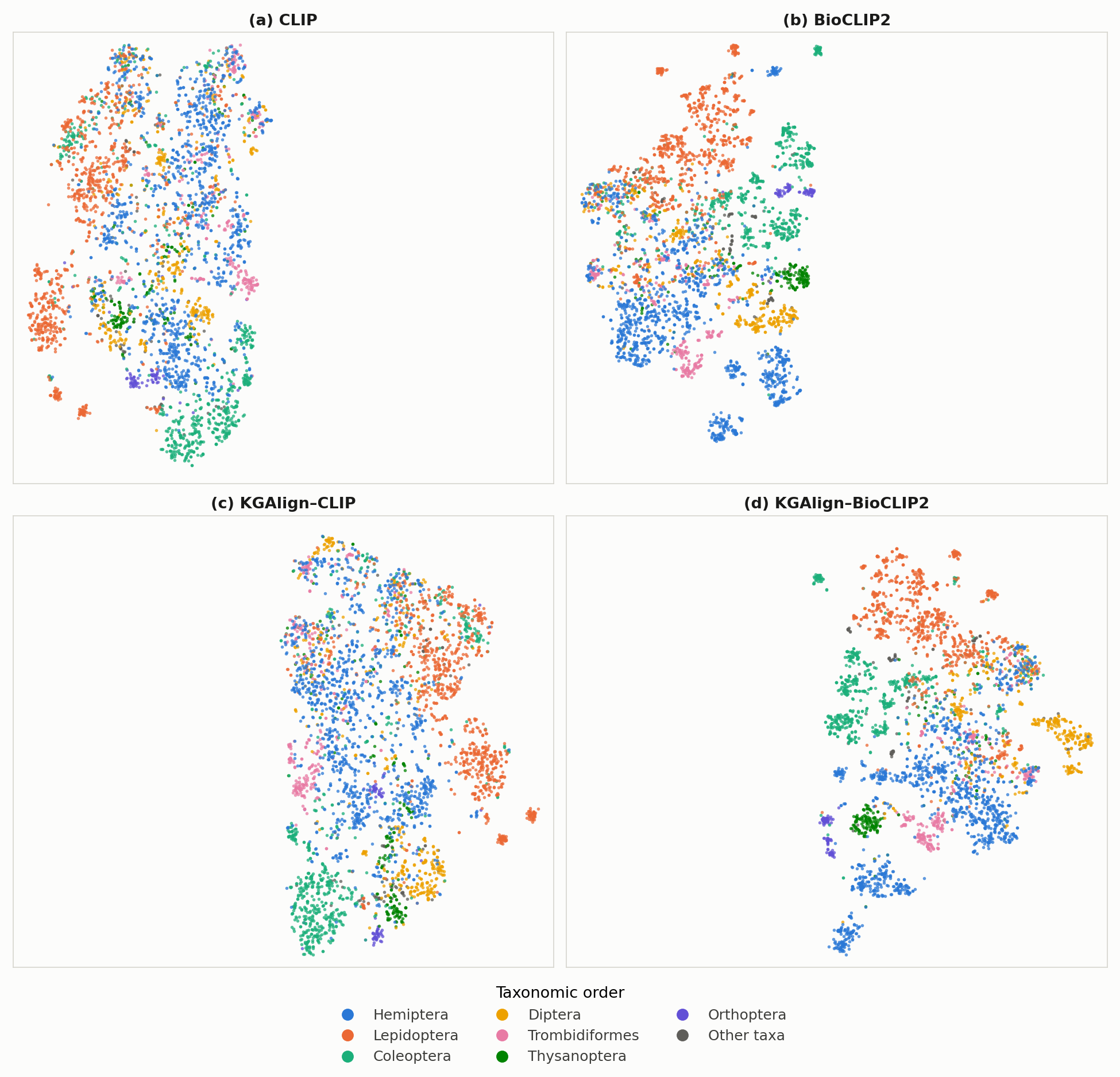}
    \caption{\textbf{Insects2} coloured by taxonomic order.}
    \label{fig:supp_tsne_insects2}
  \end{minipage}\hfill
  \begin{minipage}[t]{0.49\textwidth}
    \centering
    \includegraphics[width=\linewidth]{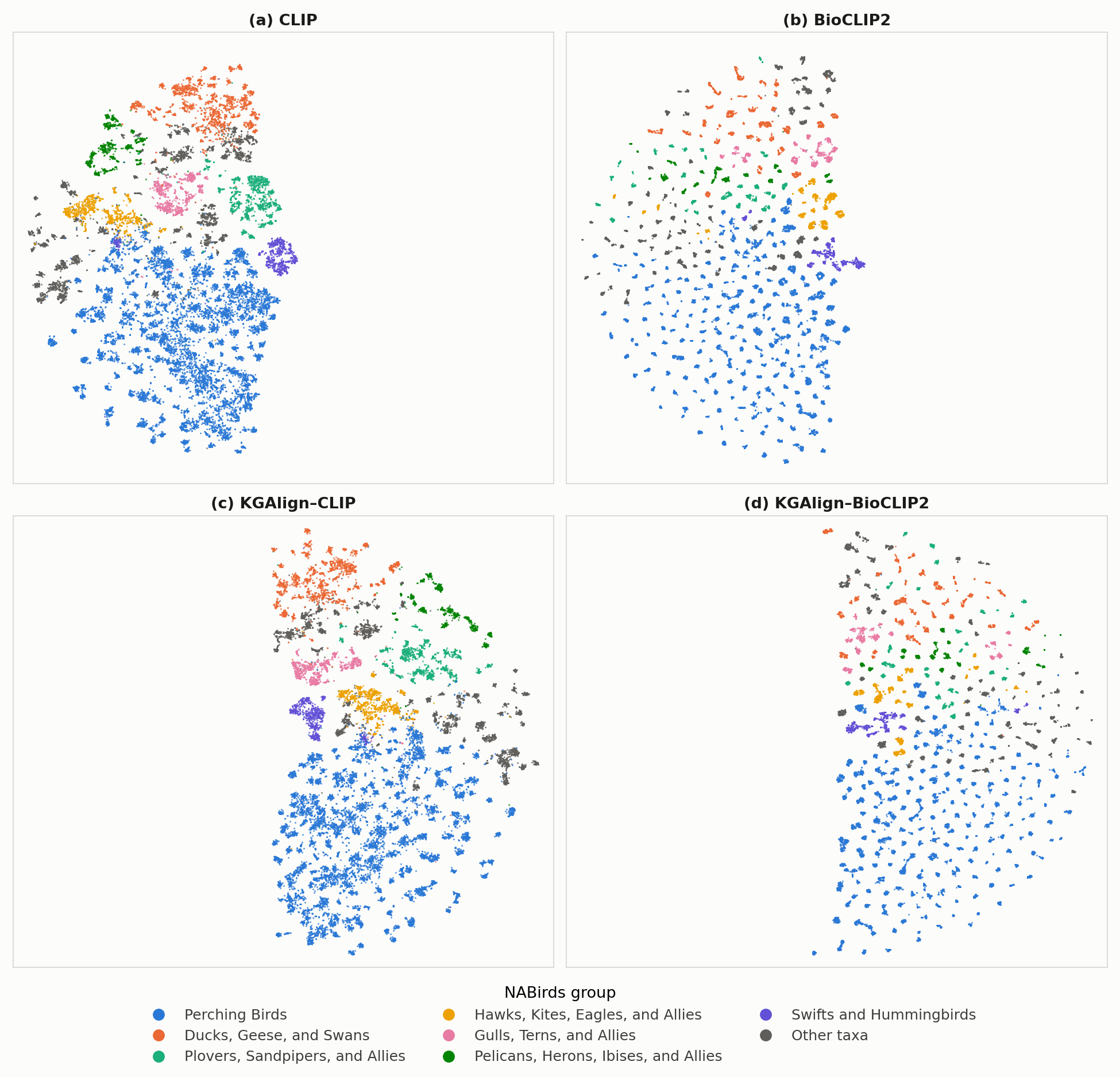}
    \caption{\textbf{NABirds} coloured by the top-level
    group of the NABirds hierarchy.}
    \label{fig:supp_tsne_nabirds}
  \end{minipage}
\end{figure*}

\begin{figure*}[p]
  \centering
  \begin{minipage}[t]{0.49\textwidth}
    \centering
    \includegraphics[width=\linewidth]{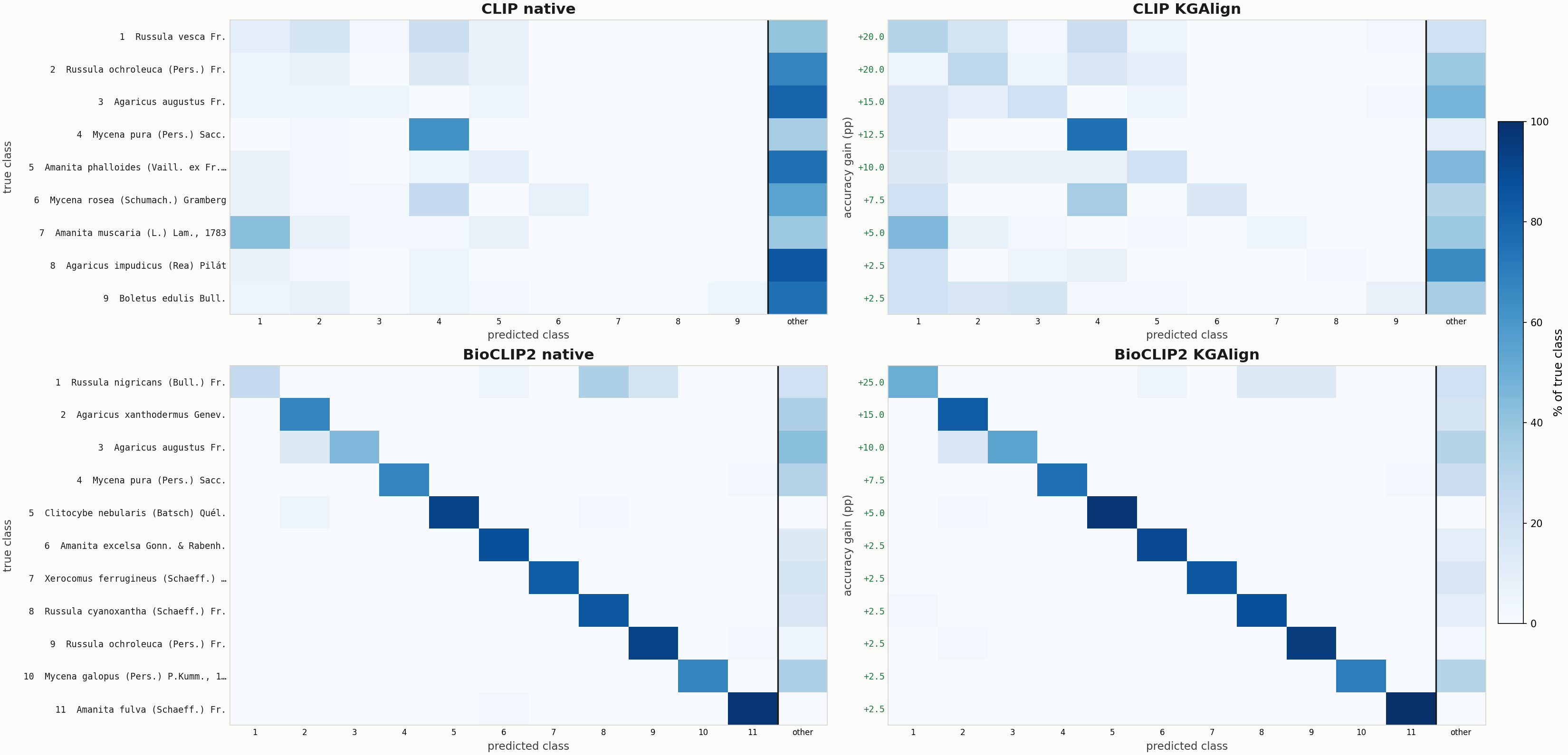}
    \caption{\textbf{Fungi} confusion matrix.}
    \label{fig:supp_cm_fungi}
  \end{minipage}\hfill
  \begin{minipage}[t]{0.49\textwidth}
    \centering
    \includegraphics[width=\linewidth]{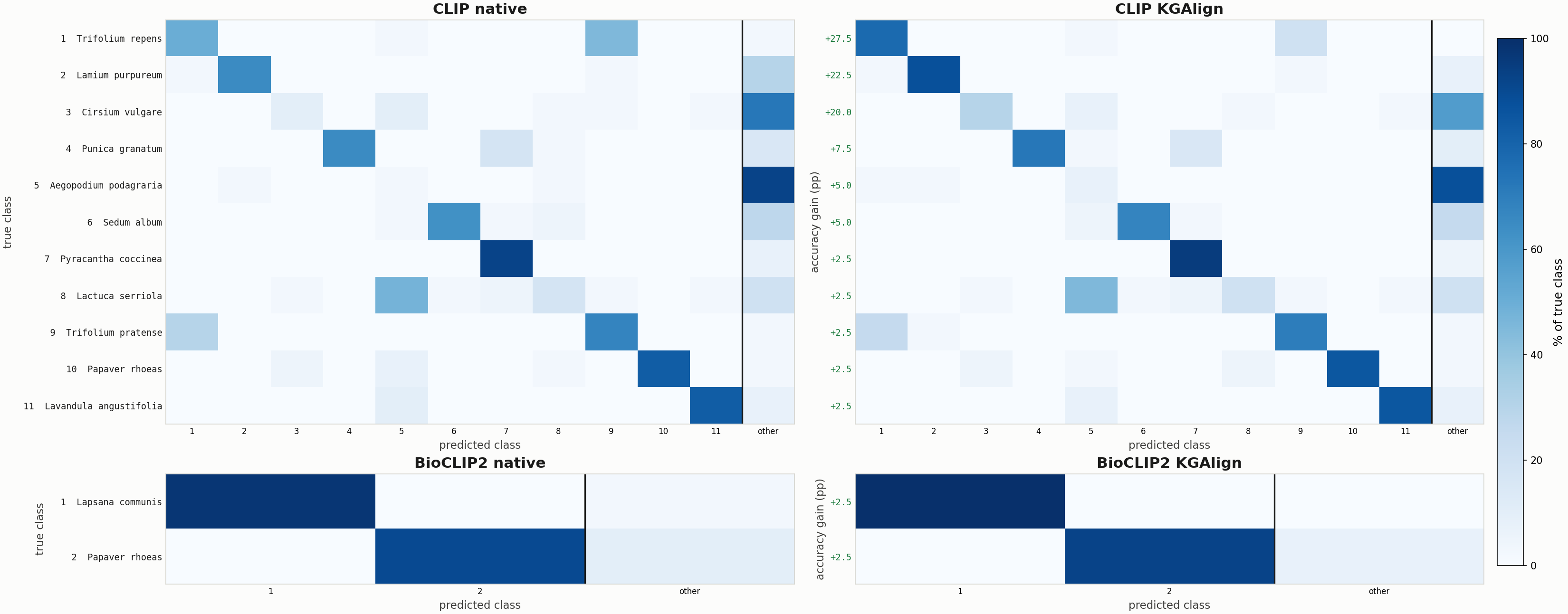}
    \caption{\textbf{PlantNet} confusion matrix.}
    \label{fig:supp_cm_plantnet}
  \end{minipage}

  \vspace{8pt}

  \begin{minipage}[t]{0.49\textwidth}
    \centering
    \includegraphics[width=\linewidth]{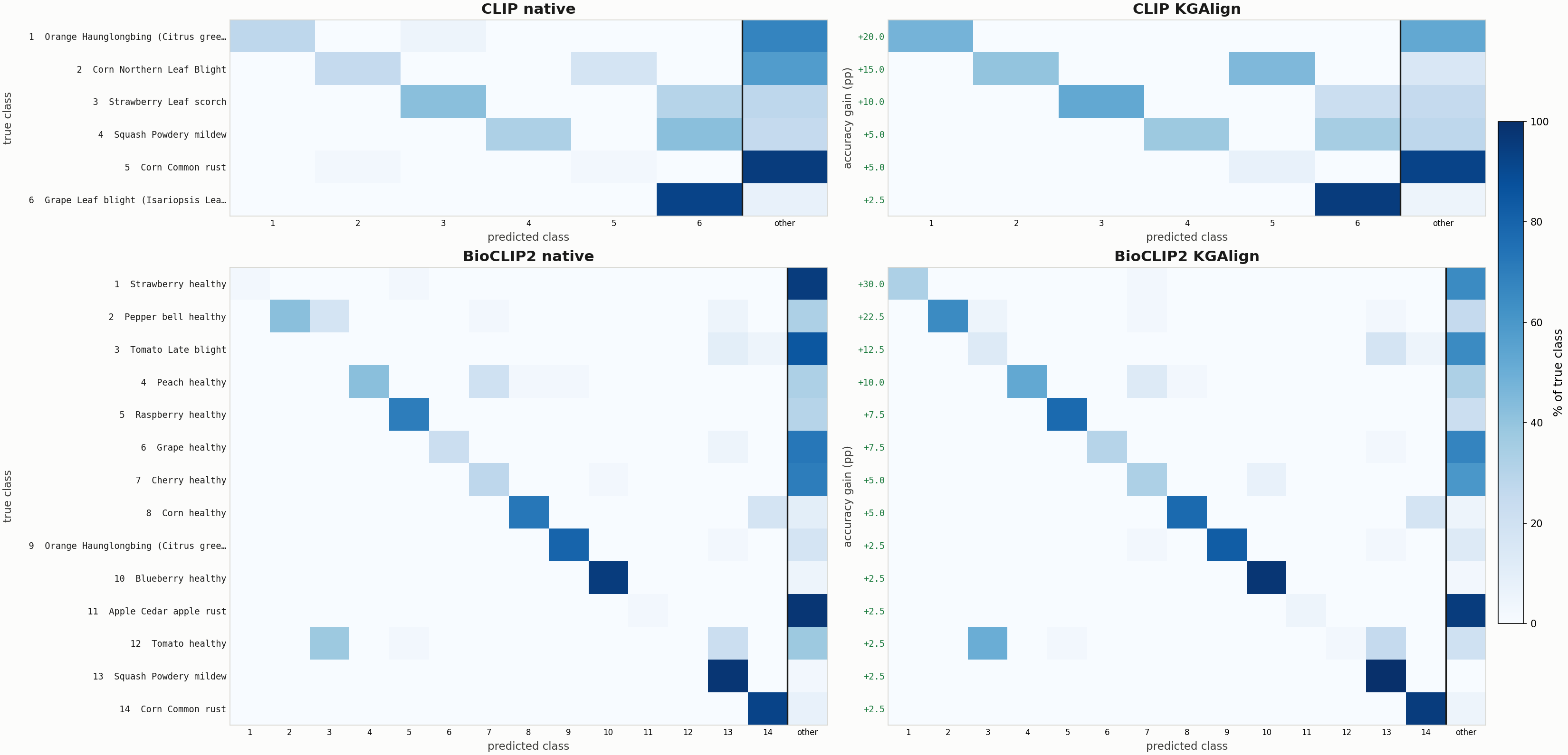}
    \caption{\textbf{PlantVillage} confusion matrix.}
    \label{fig:supp_cm_plantvillage}
  \end{minipage}\hfill
  \begin{minipage}[t]{0.49\textwidth}
    \centering
    \includegraphics[width=\linewidth]{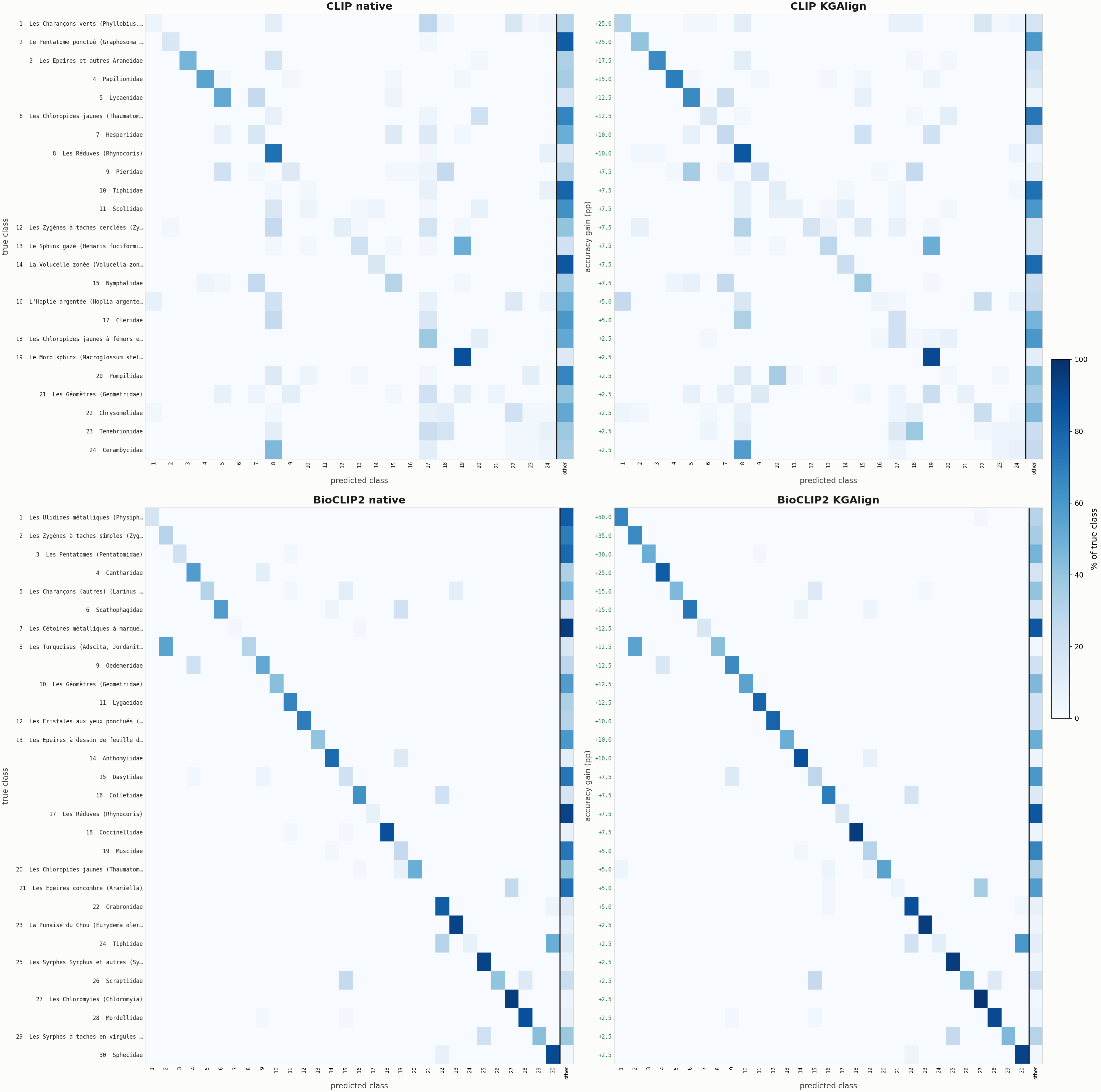}
    \caption{\textbf{Insects} confusion matrix.}
    \label{fig:supp_cm_insects}
  \end{minipage}
\end{figure*}

\begin{figure*}[p]
  \centering
  \begin{minipage}[t]{0.49\textwidth}
    \centering
    \includegraphics[width=\linewidth]{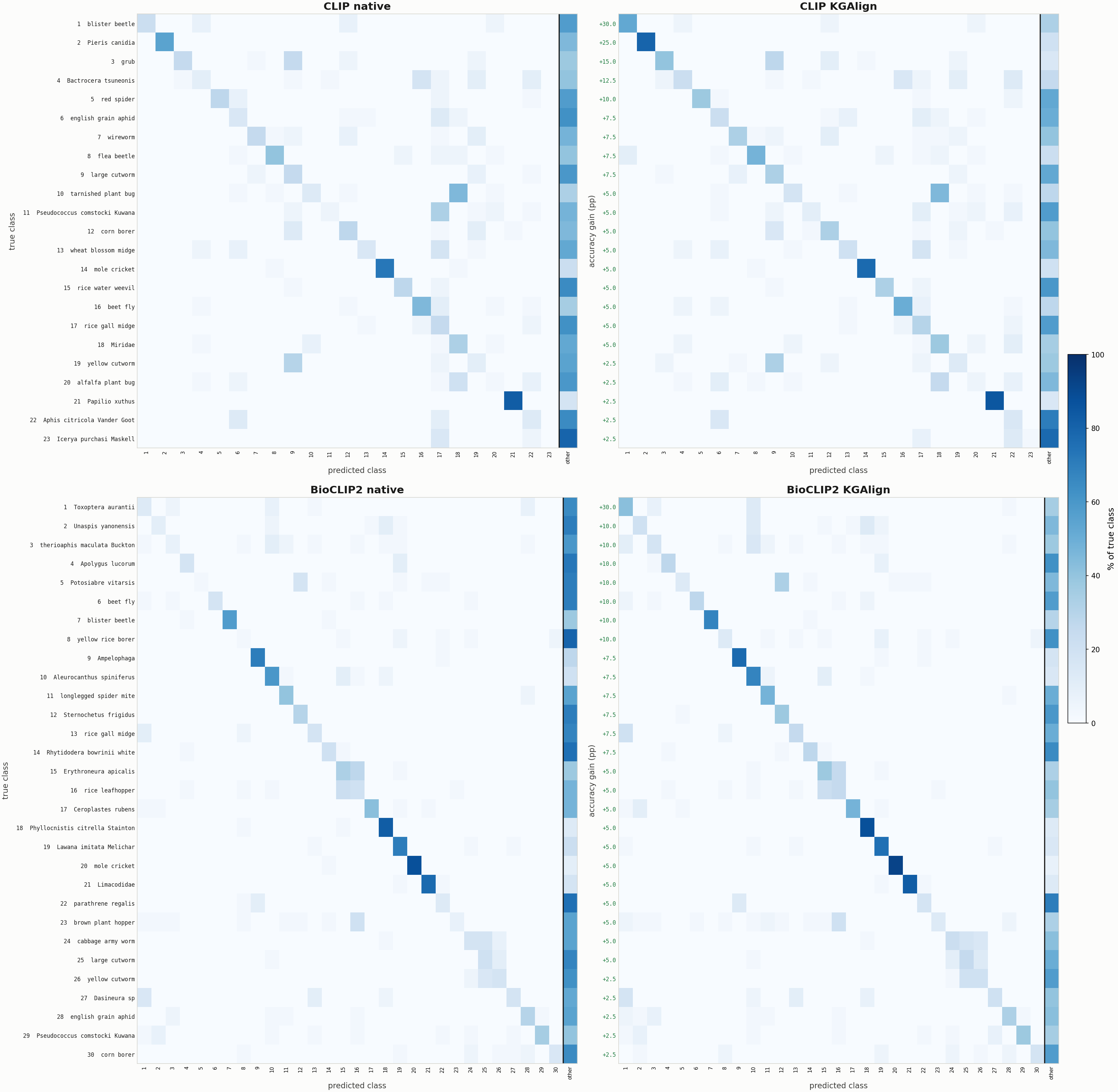}
    \caption{\textbf{Insects2} confusion matrix.}
    \label{fig:supp_cm_insects2}
  \end{minipage}\hfill
  \begin{minipage}[t]{0.49\textwidth}
    \centering
    \includegraphics[width=\linewidth]{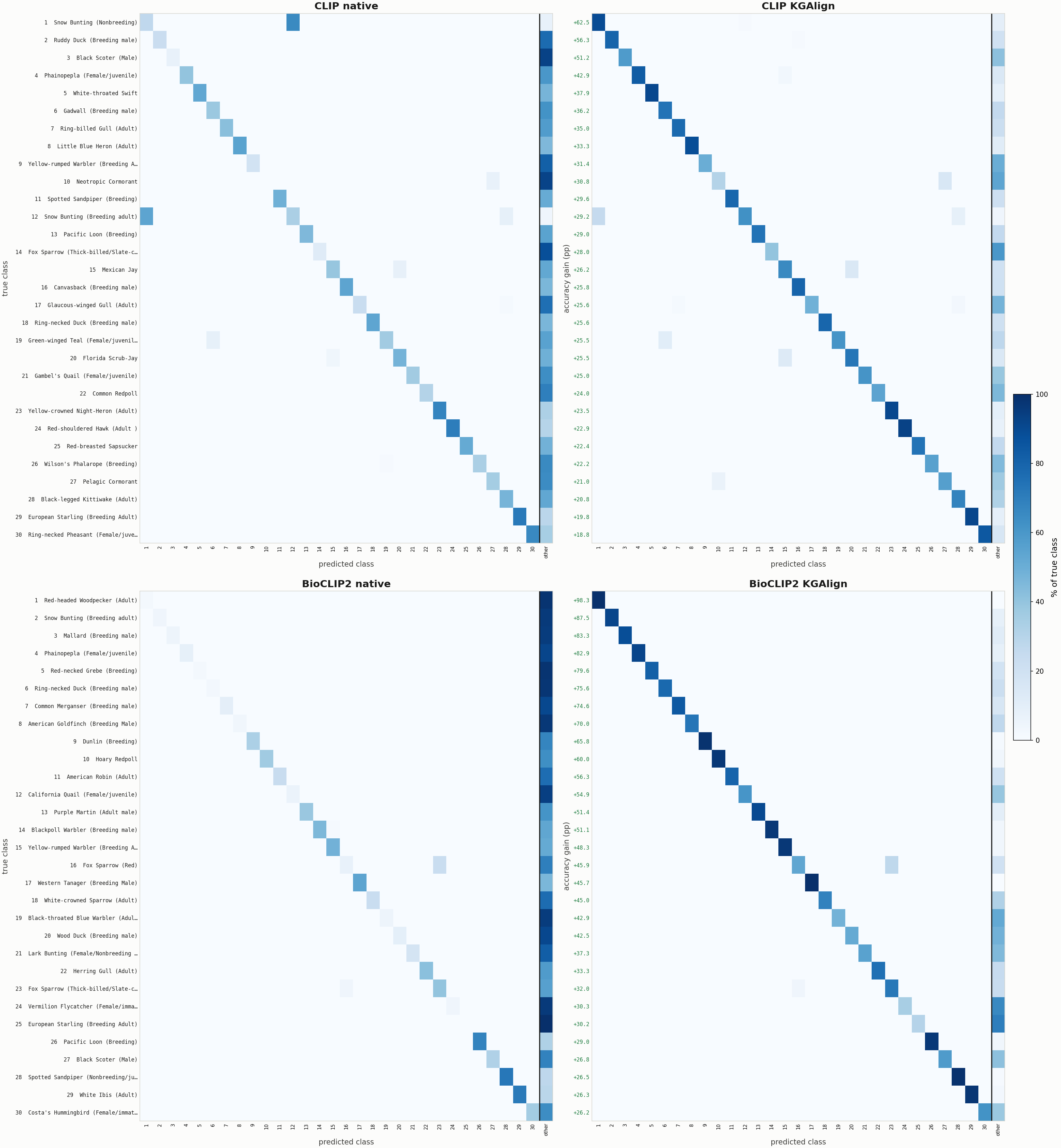}
    \caption{\textbf{NABirds} confusion matrix.}
    \label{fig:supp_cm_nabirds}
  \end{minipage}
\end{figure*}

\clearpage
\section{Knowledge-graph construction prompt for remote sensing}
\label{sec:supp_rs_prompt}

The remote-sensing knowledge graph was generated by an LLM from the ten EuroSAT
coarse categories alone, with the prompt below. The prompt
forbids the use of any target-benchmark labels, examples or descriptions, so the
resulting hierarchy carries no information about the target classes.

\begin{lstlisting}[style=prompt]
# Task: Construct a Hierarchical Remote-Sensing Knowledge Graph from Coarse Land-Cover Categories

You are an expert in remote sensing, land-use/land-cover classification, and geographic scene understanding.

Your task is to construct a hierarchical domain-knowledge representation using ONLY the ten coarse land-cover categories supplied below. The resulting knowledge graph will be used to guide the geometric alignment of a frozen vision-language model (VLM), without access to labeled target images.

## Input: EuroSAT Categories

1. AnnualCrop
2. Forest
3. HerbaceousVegetation
4. Highway
5. Industrial
6. Pasture
7. PermanentCrop
8. Residential
9. River
10. SeaLake

## Objective

Expand these coarse categories into a scientifically plausible hierarchy of finer-grained remote-sensing concepts and their visually observable properties.

The hierarchy should capture distinctions that may be useful when recognizing aerial or satellite imagery beyond the original ten classes.

**Important constraints:**

- Use only general remote-sensing and geographic domain knowledge.
- Do not reference, retrieve, or reproduce category labels from RESISC45, NWPU-RESISC45, or any other target benchmark.
- Do not attempt to predict the classes of any particular target dataset.
- Do not use target-dataset examples, annotations, or descriptions.
- Preserve the ten input labels exactly as the coarse-level nodes.
- Do not invent overly specific concepts that would be visually indistinguishable in typical overhead imagery.

## Hierarchy Construction

For each coarse category:

1. Generate approximately 15–25 finer-grained concepts, organized into 2–3 meaningful hierarchical levels beneath the original category.
2. Prefer established land-use, land-cover, landscape, and scene concepts rather than arbitrary noun phrases.
3. Ensure the concepts represent meaningful differences in spatial organization, morphology, materials, vegetation, water characteristics, or built structures.
4. Provide a short, visually grounded description (15–30 words) for each concept.
5. Identify 3–6 visually observable attributes associated with each concept.
6. Assign each node one primary parent, producing a well-formed hierarchy.
7. Allow concepts to share visual attributes across branches, but avoid duplicate concept nodes.
8. If a concept naturally belongs to multiple coarse categories, assign its most appropriate primary parent and document the ambiguity.

Do not force every category to contain the same number of concepts if this would produce artificial distinctions.

## Knowledge Relationships

Represent the hierarchy using explicit relationships:

- `is_a`: A finer concept is a specialization of its parent concept.
- `has_attribute`: A concept exhibits a visually observable property.
- `related_to`: Two concepts share meaningful semantic or visual characteristics but are not in a parent–child relationship.

Distinguish taxonomic relationships from associative relationships. Do not treat every `related_to` edge as a hierarchical edge.

## Required JSON Output

Return valid JSON with the following structure:

```json
{
  "metadata": {
    "domain": "remote_sensing",
    "source": "EuroSAT_coarse_categories",
    "hierarchy_levels": 4
  },
  "nodes": [
    {
      "id": "unique_concept_id",
      "name": "Concept name",
      "level": 1,
      "parent": null,
      "root_category": "AnnualCrop",
      "description": "Visual-semantic description",
      "attributes": [
        "attribute_1",
        "attribute_2"
      ]
    }
  ],
  "edges": [
    {
      "source": "child_id",
      "target": "parent_id",
      "relation": "is_a"
    }
  ],
  "cross_branch_relations": [
    {
      "source": "concept_id_1",
      "target": "concept_id_2",
      "relation": "related_to",
      "reason": "Brief explanation"
    }
  ]
}
```

## Validation Requirements

Before returning the JSON:

- Ensure all ten EuroSAT coarse categories are present as root nodes.
- Ensure every non-root node has exactly one valid parent.
- Ensure there are no cycles or disconnected nodes.
- Ensure `root_category` is one of the ten supplied categories.
- Ensure all node IDs are unique and every edge refers to valid IDs.
- Ensure parent levels are always lower than child levels.
- Avoid duplicates, synonyms presented as distinct classes, and concepts with indistinguishable visual definitions.
- Do not generate benchmark names or evaluation metadata.
- Return only the JSON object, with no explanatory text.

The resulting knowledge representation must be suitable for computing hierarchical distances, description-based semantic distances, and their combination for knowledge-guided vision-language alignment.
\end{lstlisting}

\clearpage
\section{Comparison with description-based classification}
\label{sec:supp_cupl}

CuPL~\cite{pratt2023cupl} replaces hand-crafted prompts with descriptions generated by a large language
model. For every class it queries the LLM with several prompts, typically collecting 20--50 descriptions,
and averages their text embeddings into a single zero-shot classifier. We evaluate a lightweight
\emph{CuPL-style} variant that uses the knowledge already available to KGAlign: a \emph{single}
LLM-generated description per class, the same one used to build the KGAlign target geometry. Each
description is encoded by the frozen backbone with the template ``\texttt{a photograph of a \{subject\}.
\{description\}}'', where \texttt{\{subject\}} is a dataset-level noun (e.g.\ \emph{bird}, \emph{fungus})
and the class name inside the description is replaced by ``the subject''. Images are then classified by
cosine similarity to these description embeddings alone.

Table~\ref{tab:bio_ablation} reports the per-dataset results. On average, CuPL-style classification is close to
native CLIP (24.05\% vs.\ 23.62\%) but varies strongly across datasets. It helps when CLIP has little
knowledge of the class names, as for Fungi (7.50\% $\rightarrow$ 23.90\%) and PlantVillage (8.16\%
$\rightarrow$ 20.86\%). It hurts considerably when the names are informative, as for NABirds (66.50\%
$\rightarrow$ 23.22\%) and PlantNet (61.40\% $\rightarrow$ 51.50\%). For BioCLIP2, which was trained to
align images with taxonomic names, replacing the name with a single description lowers mean accuracy
from 53.29\% to 18.91\%.

KGAlign uses the same single description per class in a different way. Rather than replacing the
class-name query, it uses the descriptions \emph{relationally}: the pairwise distances between the
descriptions are combined with the taxonomic distances to form the target geometry $\mathbf{D}_{\mathcal{K}}$,
and the resulting projection is applied while keeping the native class-name similarity. The knowledge
therefore shapes which relationships between classes are emphasized, while the class identity is still
carried by the pretrained name embedding. As a result, KGAlign improves both backbones on every dataset,
reaching 25.86\% (CLIP) and 55.27\% (BioCLIP2) mean accuracy, whereas the CuPL-style classifier is
unstable across datasets and collapses on the domain-specialized backbone. This indicates that the gains
of KGAlign do not come simply from adding descriptive text, but from using it to reshape the geometry of
the frozen representation.

\begin{table*}[t]
  \centering
  \small
  \setlength{\tabcolsep}{5pt}
  \begin{tabular}{llcccccccc}
    \toprule
    Backbone & Method & Fungi & PlantNet & PlantVillage & Insects & Insects2 & Plankton & NABirds & Mean \\
    \midrule
    \multirow{4}{*}{CLIP}
      & Native                          & 7.50  & 61.40 & 8.16  & 8.99  & 11.76 & 1.05  & 66.50 & 23.62 \\
      & CuPL-style~\cite{pratt2023does} & 23.90 & 51.50 & 20.86 & 23.32 & 12.94 & 12.62 & 23.22 & 24.05 \\
      & PCA                             & 10.20 & 65.40 & 9.34  & 10.77 & 12.72 & 1.45  & 68.19 & 25.44 \\
      & KGAlign (Ours)                  & 10.80    & 66.00    & 9.54    & 10.91    & 13.33    & 1.98    & 68.47    &25.86  \\
    \midrule
    \multirow{4}{*}{BioCLIP2}
      & Native                          & 83.90 & 97.10 & 30.33 & 55.31 & 27.65 & 3.95  & 74.82 & 53.29 \\
      & CuPL-style~\cite{pratt2023does} & 39.10 & 33.70 & 7.63  & 23.51 & 12.57 & 3.98  & 11.89 & 18.91 \\
      & PCA                             & 85.40 & 97.30 & 31.97 & 58.27 & 29.04 & 5.20  & 76.58 & 54.82 \\
      & KGAlign (Ours)                  & 85.90    & 97.30    & 32.63    & 58.82    & 29.51    & 5.61    & 77.11    & 55.27 \\
    \bottomrule
  \end{tabular}
  \caption{Zero-shot top-1 accuracy (\%) on the seven biological benchmarks.
  \emph{CuPL-style} classifies images against one LLM-generated description per class.}
  \label{tab:bio_ablation}
\end{table*}

\end{document}